\documentclass[journal]{IEEEtaes}

\usepackage{amsmath,amsfonts,amssymb}
\usepackage{bbm}
\usepackage{algorithmic}
\usepackage{algorithm}
\usepackage{graphicx}
\usepackage{cite}
\usepackage{stfloats}
\usepackage{multirow}
\usepackage{threeparttable}
\usepackage{xcolor} 

\jvol{XX}
\jnum{XX}
\paper{XXXXXXX}
\pubyear{2026}
\publisheddate{xxxx 00 0000}
\currentdate{xxxx 00 0000}

\makeatletter
\renewcommand{\p@subsection}{\thesection-}
\makeatother

\newcommand{\NM}{\mathrm{N\!M}}

\newcommand{\IREQ}{\mathrm{I_{REQ}}}

\newcommand{\PH}[1]{\mathrm{P}_{\mathrm{H},#1}}
\newcommand{\PA}[2]{\mathrm{P}_{\mathrm{A},#1,#2}}

\begin{document}

\title{Integrity Monitoring for GNSS Precise Positioning with Ambiguity Resolution}

\author{Shizhuang Wang}
\member{Member, IEEE}
\affil{Shanghai Jiao Tong University, Shanghai, China\\Nanyang Technological University, Singapore}
\author{Yuhang Gong}
\affil{Shanghai Jiao Tong University, Shanghai, China}
\author{Jiaju Wang}
\affil{Shanghai Jiao Tong University, Shanghai, China}
\author{Xingqun Zhan}
\member{Senior Member, IEEE}
\affil{Shanghai Jiao Tong University, Shanghai, China}

\corresp{{\itshape Corresponding author: Xingqun Zhan.}}
\authoraddress{Shizhuang Wang is with the School of Aeronautics and Astronautics, Shanghai Jiao Tong University, Shanghai, China, and he is also with the School of Electrical and Electronic Engineering, Nanyang Technological University, Singapore, Email: sz.wang@sjtu.edu.cn. Yuhang Gong, Jiaju Wang, and Xingqun Zhan are all with the School of Aeronautics and Astronautics, Shanghai Jiao Tong University, Shanghai, China, Emails: \{gongyuhang, wangjiaju, xqzhan\}@sjtu.edu.cn}  

\markboth{WANG ET AL.}{INTEGRITY MONITORING FOR GNSS PRECISE POSITIONING WITH AMBIGUITY RESOLUTION}
\maketitle

\begin{abstract}
Carrier-phase integer ambiguity resolution is crucial for achieving rapid and precise positioning with global navigation satellite systems (GNSS). However, GNSS precise positioning with ambiguity resolution may produce hazardously large position errors due to measurement faults and incorrect ambiguity fixes. To ensure navigation integrity for safety-critical applications such as advanced air mobility and autonomous driving, we propose the first integrity monitoring approach for GNSS precise positioning that rigorously protects against both threats simultaneously. Two challenges that were not addressed in prior studies are identified: (a) the probability density of measurement faults is unknown, and (b) the occurrence of measurement faults affects the probability of incorrect ambiguity fixing. In response, the proposed approach introduces a dual-layer multiple hypothesis solution separation (DL-MHSS) scheme, where 
the first-layer hypotheses are associated with measurement faults and the second-layer hypotheses correspond to incorrect-fix events of each fault-tolerant solution. Ambiguities are fixed using integer bootstrapping, so that the probabilities of the second-layer events are available in closed form. This scheme enables fault detection based on solution separation and a rigorous evaluation of protection levels, which requires neither the distribution of measurement faults nor the assumption on the probability of incorrect-fix events. Also, partial ambiguity resolution is considered to improve the integrity performance. Illustrative examples demonstrate the effectiveness of the proposed approach and show that enabling ambiguity resolution benefits navigation accuracy and integrity performance.   

\end{abstract}


\vfill\newpage

\section{Introduction}\label{sec1}

\emph{Integrity} measures the trust that can be placed in the correctness of navigation information \cite{icao_annex10}. The concept was first introduced in civil aviation in the 1980s to ensure flight safety. Beyond conventional civil aviation, emerging safety-critical applications such as advanced air mobility (AAM) and automated vehicles (AVs) also require high-integrity positioning solutions \cite{reid2019}. A positioning solution is considered to have high integrity if the probability that its position error exceeds a known bound is below a specified, extremely low risk threshold. This risk threshold is referred to as the target integrity risk, and this bound is known as the \emph{protection level} (PL) \cite{icao_annex10}. Thus, \emph{integrity monitoring} is  a critical component of navigation systems used in safety-critical applications: it detects any potential fault in the navigation system and evaluates the associated  position error bounds, i.e., protection levels \cite{blanch2015, joerger2014, blanch2022, racelis2026, joerger2016}.

Global navigation satellite systems (GNSS) can offer global, real-time, all-weather, and continuous positioning. Single point positioning (SPP) uses code observations and achieves meter-level accuracy, whereas centimeter-level accuracy is achieved by carrier-phase positioning systems such as real-time kinematic (RTK), precise point positioning (PPP), and PPP with fast ambiguity resolution (known as PPP-RTK) \cite{teunissen2017handbook,wubbena2005}. However, carrier phases contain unknown integer cycle ambiguities, which must be estimated together with other unknown parameters such as position coordinates and clock offsets. If these cycle ambiguities are treated as real-valued variables, one obtains the position estimate that is called a \emph{float solution}. Resolving them as integers instead, known as \emph{ambiguity resolution}, produces the \emph{fixed solution}. Because ambiguity resolution exploits the integer nature of the ambiguities, it is critical for rapid and precise positioning \cite{teunissen2008fix}.

Civil aviation requires high navigation integrity but only moderate accuracy; for example, during an approach down to 200 ft above the runway, the vertical protection level under a target integrity risk of $10^{-7}$ per approach must remain below 35 m. Surveying, in contrast, requires centimeter-level accuracy but has only minimal integrity requirements. Safety-critical autonomous systems such as AAM aircraft and AVs require both, which cannot be achieved by code-based positioning. This work therefore focuses on integrity monitoring for GNSS carrier-phase positioning with ambiguity resolution.

Receiver autonomous integrity monitoring (RAIM) is a well-known GNSS integrity monitoring approach that has been used in aviation for decades \cite{brown1992}. It has recently evolved into advanced RAIM (ARAIM), with fully refined architectures and algorithms based on multiple hypothesis solution separation (MHSS) \cite{blanch2015, joerger2014, blanch2022, racelis2026}. Because RAIM and ARAIM are designed for GNSS single point positioning (SPP), their protection levels are generally too large for AAM and AV applications.

\begin{figure}[!t]
\centering
\includegraphics[width=2.5in]{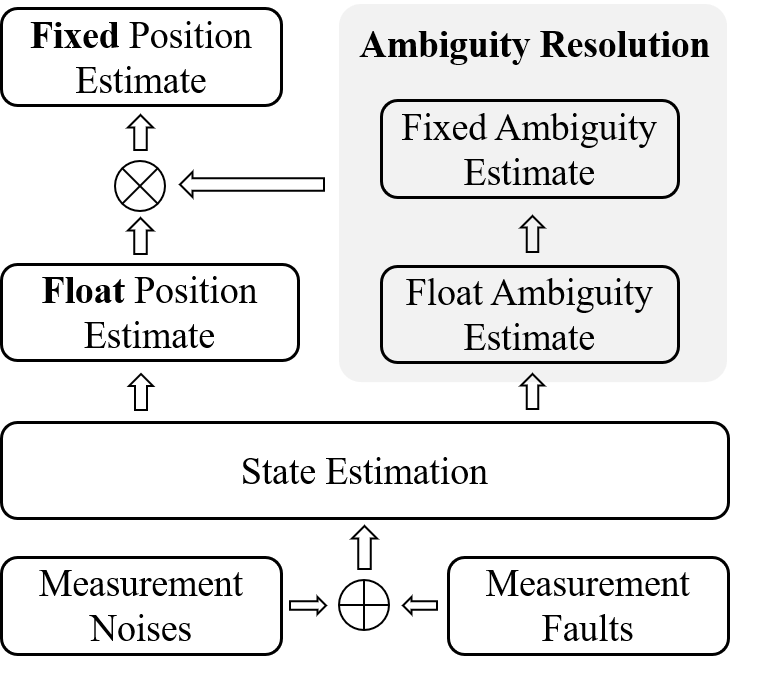}
\caption{Pipeline of GNSS carrier-phase positioning and two threats: measurement faults and incorrect ambiguity resolution.}
\label{fig_flowchart}
\end{figure}

Consequently, it is important to develop an integrity monitoring algorithm for GNSS carrier-phase positioning with ambiguity resolution. \textbf{Fig.~\ref{fig_flowchart}} illustrates the processing chain of GNSS carrier-phase positioning and analyzes the impacts of two types of threats on the positioning error. The first type is \emph{measurement faults}, which includes the faults in GNSS raw observations and the faults in GNSS correction products. The former faults are usually caused by multipath, non-line-of-sight (NLOS) signal reception, undetected cycle slips, etc. The latter include the faults in the satellite orbit, clock, or signal bias products, the faults in atmospheric corrections, and the faults in RTK correction products. The second type of threats is from incorrect ambiguity resolution, i.e., the event that the fixed ambiguities are different from the true values. Existing studies about integrity monitoring of GNSS carrier-phase positioning can be divided into three categories.

1) \textit{Ambiguity-float positioning against measurement faults.} Gunning \textit{et al.} designed an MHSS-based integrity monitoring algorithm for ambiguity-float PPP \cite{gunning2018} and also showed that it outperforms innovation-based integrity monitoring schemes. Blanch \textit{et al.} then proposed effective approaches to reduce its computational load \cite{blanch2019}, and the algorithm was further extended to the tight integration of PPP and an inertial measurement unit (IMU) \cite{gunning2019}. These methods do not account for ambiguity resolution.

2) \textit{Ambiguity-fixed positioning in fault-free conditions.} Khanafseh and Pervan developed an approach to evaluate the position-domain integrity risk coming from incorrect ambiguity fixes, assuming the GNSS measurements to be fault-free \cite{khanafseh2010}. In this approach, ambiguity resolution is implemented with integer bootstrapping \cite{teunissen1998}. Green and Humphreys proposed a data-driven approach to evaluate the fault-free position-domain integrity risk of generalized integer aperture bootstrapping \cite{green2019}.

3) \textit{Ambiguity-fixed positioning with both measurement faults and incorrect ambiguity fixes.} Since measurement faults and incorrect fixes can result in hazardously large positioning errors, both threats must be considered. The approach in \cite{zhang2024} applies MHSS to PPP-RTK, but assumes that the probability of incorrect ambiguity resolution is a known constant. This assumption generally does not hold, because measurement faults introduce biases into the float
ambiguities, thereby affecting the probability of incorrect fixes. Moreover, since the probability density of the faults is unknown, the probability of incorrect ambiguity fixes cannot be accurately computed. For the same reason, we \emph{cannot} develop an integrity monitoring method for GNSS carrier-phase positioning with ambiguity resolution by simply combining the methods in the first two categories, for example combining \cite{gunning2018} and \cite{khanafseh2010}.

This paper develops an integrity monitoring approach for GNSS carrier-phase positioning by considering both measurement faults and incorrect ambiguity resolution. Two challenges left unaddressed in prior studies motivate this research: (a) the probability density of measurement faults is unknown, and (b) the occurrence of measurement faults affects the probability of incorrect ambiguity fixes. The contributions of this work are as follows. First, a dual-layer multiple hypothesis solution separation (DL-MHSS) scheme is proposed. The first layer of hypotheses accounts for measurement faults, and the second layer accounts for the incorrect-fix events of each fault-tolerant solution. In this way, the probability density of measurement faults is not needed while evaluating the probability of the second-layer events. Second, the fault detector and the  protection levels are derived under the DL-MHSS scheme. Partial ambiguity resolution is also considered to improve navigation integrity. Finally, illustrative examples demonstrate the proposed integrity monitoring algorithm. This article builds upon our prior conference paper \cite{wang2023itm} and extends it in three main aspects: new derivations for the protection levels, new bounds for the false alert probability, and also the incorporation of partial ambiguity resolution.

The remainder of this paper is organized as follows. Section~\ref{sec2} describes the GNSS measurement model and revisits the associated estimation and ambiguity resolution methods. Section~\ref{sec3} develops the DL-MHSS integrity monitoring algorithm. Section~\ref{sec4} presents the illustrative examples, and Section~\ref{sec5} concludes the paper.

\section{GNSS Measurement Model, State Estimation, and Ambiguity Resolution}\label{sec2}

\subsection{Mixed-Integer GNSS Measurement Model}
\label{sec: 2-A}

Let $\left[ \mathbf{A}, \mathbf{B} \right]$ be a given $n \times (k+m)$ matrix of full column rank, and let $\mathbf{Q}_{yy}$ be a given $n\times n$ positive definite matrix. Under the fault-free condition, the measurement model can be formulated as a mixed-integer model \cite{teunissen1995}
\begin{equation}
\label{eq-II-A-1}
\boldsymbol{y}=\mathbf{A}\boldsymbol{a}+\mathbf{B}\boldsymbol{b}+\boldsymbol{\varepsilon}
\end{equation}
where $\boldsymbol{y}\in \mathbb{R} ^{n}$ denotes the linearized measurement vector consisting of carrier-phase and pseudorange observations. If applicable, corrections are applied to the observations. Here, $\boldsymbol{\varepsilon}\sim \mathcal{N} (\mathbf{0}, \mathbf{Q}_{yy})$ is the measurement noise that is zero-mean Gaussian with covariance $\mathbf{Q}_{yy}$. And the integer vector $\boldsymbol{a} \in \mathbb{Z} ^{k}$ collects carrier-phase ambiguities, and the real-valued vector $\boldsymbol{b} \in \mathbb{R} ^{m}$ contains other parameters, such as the position coordinates and clock offsets. Note that this model is not restricted to a single epoch: $\boldsymbol{y}$ may collect observations from multiple epochs, in which case $\left[\mathbf{A}, \mathbf{B}\right]$ and $\left(\boldsymbol{a}, \boldsymbol{b}\right)$ are constructed accordingly.

To account for measurement faults, consider a set of \textit{mutually exclusive and jointly exhaustive} hypotheses $\mathcal{H}_0$, $\mathcal{H}_{1}$, $\cdots$, $\mathcal{H}_{N}$, with their prior probabilities $\PH{i}=\mathrm{P}( \mathcal{H}_i)$. Under $\mathcal{H}_i$, the measurement model becomes
\begin{equation}
\label{eq-II-A-2}
\boldsymbol{y}=\mathbf{A}\boldsymbol{a}+\mathbf{B}\boldsymbol{b}+\boldsymbol{\varepsilon}+\mathbf{F}_{i}\boldsymbol{\delta}_{i}
\end{equation}
where $\boldsymbol{\delta}_{i}$ denotes the unknown fault vector with arbitrary entries, and $\mathbf{F}_{i}$ represents a known matrix indicating the indices of faulted measurements.  For example, if the 2nd and 3rd measurements are faulted under $\mathcal{H}_i$, then
\begin{equation}
\label{eq-II-A-3}
\mathbf{F}_{i}=\left[\begin{matrix}
0 & 1 & 0 & \cdots & 0 \\
0 & 0 & 1 & \cdots & 0
\end{matrix}\right]^{\top}, \quad
\boldsymbol{\delta}_{i}=\left[\begin{matrix}
\delta_{i,1} \\
\delta_{i,2}
\end{matrix}\right] \in \mathbb{R}^{2} .
\end{equation}
$\mathcal{H}_0$ denotes the fault-free hypothesis, for which $\mathbf{F}_{0}=\mathbf{0}$.

\subsection{State Estimation with Ambiguity Resolution}
\label{sec: 2-B}

Parameter estimation with the measurement model in (\ref{eq-II-A-1}) is often achieved with three steps: (a) float solution, (b) ambiguity resolution, and (c) fixed solution \cite{teunissen1995}. 

\textbf{Float Solution.} By disregarding the integer nature of $\boldsymbol{a}$, the weighted least-squares estimator yields
\begin{align}
\label{eq-II-B-1}
\left[ \begin{matrix}	\hat{\boldsymbol{a}}\\	\hat{\boldsymbol{b}}\\\end{matrix} \right] &= \mathbf{P} \left[ \begin{matrix}	\mathbf{A}^{\top} \mathbf{W}\\	\mathbf{B}^{\top} \mathbf{W}\\\end{matrix} \right] \boldsymbol{y} \triangleq \left[ \begin{matrix}	\mathbf{S}_{a}\\	\mathbf{S}_{b}\\\end{matrix} \right] \boldsymbol{y}, \\
\label{eq-II-B-4}
\mathbf{P} &= \left[ \begin{matrix}	\mathbf{Q}_{\hat{a}\hat{a}}&		\mathbf{Q}_{\hat{a}\hat{b}}\\	\mathbf{Q}_{\hat{b}\hat{a}}&		\mathbf{Q}_{\hat{b}\hat{b}}\\\end{matrix} \right] = \left[ \begin{matrix}	\mathbf{A}^{\top}\mathbf{W}\mathbf{A}&		\mathbf{A}^{\top}\mathbf{W}\mathbf{B}\\	\mathbf{B}^{\top}\mathbf{W}\mathbf{A}&		\mathbf{B}^{\top}\mathbf{W}\mathbf{B}\\\end{matrix} \right] ^{-1}
\end{align}
where $\mathbf{W}=\mathbf{Q}^{-1}_{yy}$ denotes the weighting matrix, and  $\mathbf{P}$ is the covariance of the estimation error. These estimates are referred to as the \emph{float solution}. The float solution may also be produced by recursive estimators such as a Kalman filter or a sliding-window least-squares estimator. These estimators are equivalent to \eqref{eq-II-B-1} when the measurement noise in \eqref{eq-II-A-1} is Gaussian; so the following properties hold for all these estimators.

Under $\mathcal{H}_0$, the float solution is distributed as
\begin{equation}
\label{eq-II-B-3}
\mathcal{H} _0: \left[ \begin{matrix}	\hat{\boldsymbol{a}}\\	\hat{\boldsymbol{b}}\\\end{matrix} \right] \sim \mathcal{N} \left( \left[ \begin{matrix}	\boldsymbol{a}\\	\boldsymbol{b}\\\end{matrix} \right], ~~  \left[ \begin{matrix}	\mathbf{Q}_{\hat{a}\hat{a}}&		\mathbf{Q}_{\hat{a}\hat{b}}\\	\mathbf{Q}_{\hat{b}\hat{a}}&		\mathbf{Q}_{\hat{b}\hat{b}}\\\end{matrix} \right] \right)
\end{equation}
Under a fault hypothesis $\mathcal{H}_i$, the covariance is unchanged but the solution becomes biased:
\begin{equation}
\label{eq-II-B-5}
\mathcal{H} _i: \left[ \begin{matrix}	\hat{\boldsymbol{a}}\\	\hat{\boldsymbol{b}}\\\end{matrix} \right] \sim \mathcal{N} \left( \left[ \begin{matrix}	\boldsymbol{a}+\boldsymbol{v}_{a,i}\\	\boldsymbol{b}+\boldsymbol{v}_{b,i}\\\end{matrix} \right], ~~ \left[ \begin{matrix}	\mathbf{Q}_{\hat{a}\hat{a}}&		\mathbf{Q}_{\hat{a}\hat{b}}\\	\mathbf{Q}_{\hat{b}\hat{a}}&		\mathbf{Q}_{\hat{b}\hat{b}}\\\end{matrix} \right] \right)
\end{equation}
in which the biases are determined by the unknown fault vector $\boldsymbol{\delta}_{i}$: $\boldsymbol{v}_{a,i} = \mathbf{S}_{a} \mathbf{F}_{i} \boldsymbol{\delta}_{i}$ and $\boldsymbol{v}_{b,i} = \mathbf{S}_{b} \mathbf{F}_{i} \boldsymbol{\delta}_{i} $.
We do not make any assumption on the magnitude or the distribution of $\boldsymbol{\delta}_{i}$, and thus $\boldsymbol{v}_{a,i}$ and $\boldsymbol{v}_{b,i}$ are also unknown.

\textbf{Ambiguity Resolution.} This step then maps the float ambiguity vector to an integer vector:
\begin{equation}
\label{eq-II-B-7}
\breve{\boldsymbol{a}}=\mathcal{I} \left( \hat{\boldsymbol{a}} \right)
\end{equation}
where $\mathcal{I}: \mathbb{R} ^k\rightarrow \mathbb{Z} ^k$ is a many-to-one integer estimator, such as integer rounding, integer bootstrapping (IB) \cite{teunissen1998}, or integer least-squares (ILS) \cite{teunissen1995}. There is one \textit{correct-fix} event ($\breve{\boldsymbol{a}}=\boldsymbol{a}$) and infinitely many \textit{incorrect-fix} events ($\breve{\boldsymbol{a}}\ne\boldsymbol{a}$). Let the integer vector $\boldsymbol\Delta = \breve{\boldsymbol{a}} - \boldsymbol{a}$ represent the \textit{ambiguity offset}, and it is a random variable because $\hat{\boldsymbol{a}}$ is a random variable. Let $j$ index the possible values of $\boldsymbol\Delta$, and let $\mathcal{A}_{j}$ denote the event $\boldsymbol\Delta=\boldsymbol\Delta_{j}$. The probability of this event is given as
\begin{equation}
\label{eq-II-B-9}
\mathrm{P}\left( \mathcal{A}_{j} \right)=\mathrm{P} \left( \mathcal{I} \left( \hat{\boldsymbol{a}} \right)=\boldsymbol{a}+\boldsymbol\Delta_j \right) .
\end{equation}
The case $j=0$ corresponds to the correct-fix event, and $\mathrm{P}\left( \mathcal{A}_0 \right)$ is the \emph{success rate}. This gives the probability mass function (PMF) of the ambiguity offset, which depends on both the distribution of $\hat{\boldsymbol{a}}$ and the integer estimator $\mathcal{I}$.

\textbf{Fixed Solution.} Finally, the fixed solution is obtained by conditioning the float solution on the fixed ambiguities:
\begin{equation}
\label{eq-II-B-10}
\breve{\boldsymbol{b}}=\hat{\boldsymbol{b}}-\mathbf{Q}_{\hat{b}\hat{a}}\mathbf{Q}_{\hat{a}\hat{a}}^{-1} \left( \hat{\boldsymbol{a}}-\breve{\boldsymbol{a}} \right) .
\end{equation}
Hence, under a hypothesis $\mathcal{H}_i$ with a fault vector $\boldsymbol{\delta}_i$:
\begin{equation}
\breve{\boldsymbol{b}}=\boldsymbol{b}+\left(\mathbf{S}_{b} - \mathbf{Q}_{\hat{b}\hat{a}}\mathbf{Q}_{\hat{a}\hat{a}}^{-1}\mathbf{S}_{a}\right) \mathbf{F}_{i} \boldsymbol{\delta}_{i}+\mathbf{Q}_{\hat{b}\hat{a}}\mathbf{Q}_{\hat{a}\hat{a}}^{-1} \boldsymbol\Delta + \breve{\boldsymbol{\epsilon}}_b
\end{equation}
where $\breve{\boldsymbol{\epsilon}}_b$ is the noise component of the fixed solution, 
\begin{equation}
\breve{\boldsymbol{\epsilon}}_b = \left(\mathbf{S}_{b} - \mathbf{Q}_{\hat{b}\hat{a}}\mathbf{Q}_{\hat{a}\hat{a}}^{-1}\mathbf{S}_{a}\right) \boldsymbol{\varepsilon},
\end{equation}
where $\boldsymbol{\varepsilon}$ denotes the measurement noise in \eqref{eq-II-A-1}. As shown in Lemma 1 in the Appendix \ref{appendix-A}, $\breve{\boldsymbol{\epsilon}}_b$ is independent of the ambiguity offset $\boldsymbol{\Delta}$ and it follows
\begin{equation}
    \breve{\boldsymbol{\epsilon}}_b \sim \mathcal{N}(\boldsymbol{0}, ~\mathbf{Q}_{\breve{b}\breve{b}}), \quad \mathbf{Q}_{\breve{b}\breve{b}} = \mathbf{Q}_{\hat{b}\hat{b}}-\mathbf{Q}_{\hat{b}\hat{a}}\mathbf{Q}_{\hat{a}\hat{a}}^{-1}\mathbf{Q}_{\hat{a}\hat{b}}.
\end{equation}
Therefore, under the joint hypothesis $\mathcal{H}_{i} \cap \boldsymbol{\delta}_{i} \cap \mathcal{A}_{j}$, the fixed solution is distributed as
\begin{equation}
\label{eq-II-B-13}
\mathcal{H}_{i} \cap \boldsymbol{\delta}_{i} \cap \mathcal{A}_{j}:\ \breve{\boldsymbol{b}}\sim \mathcal{N} \left(\boldsymbol{b}+\boldsymbol{\eta}_{i,j}, \ \mathbf{Q}_{\breve{b}\breve{b}} \right)
\end{equation}
with
\begin{equation}
\label{eq-II-B-14}
\boldsymbol{\eta}_{i,j}=\left(\mathbf{S}_{b} - \mathbf{Q}_{\hat{b}\hat{a}}\mathbf{Q}_{\hat{a}\hat{a}}^{-1}\mathbf{S}_{a}\right) \mathbf{F}_{i} \boldsymbol{\delta}_{i} + \mathbf{Q}_{\hat{b}\hat{a}}\mathbf{Q}_{\hat{a}\hat{a}}^{-1} \boldsymbol \Delta_{j} .
\end{equation}
Equations \eqref{eq-II-B-13} and   \eqref{eq-II-B-14} quantify the joint impact of faults and incorrect fixes; in such cases the fixed solution may be worse than the float solution. Note that because $\breve{\boldsymbol{a}}$ depends on $\hat{\boldsymbol{a}}$, the fault vector also changes the probabilities of the correct- and incorrect-fix events.

By the law of total probability, the probability density function (PDF) of the fixed solution is
\begin{align}
\label{eq-II-C-1}
\boldsymbol{f}_{\breve{b}}\left( \boldsymbol{\beta} \right) = {} & \sum_{i=0}^N \mathrm{P}\left( \mathcal{H}_i \right) \int \sum_{j}
\boldsymbol{\varphi} \left(\boldsymbol{\beta} \middle|\boldsymbol{b}+\boldsymbol{\eta}_{i,j}, \mathbf{Q}_{\breve{b}\breve{b}} \right) \nonumber \\
& \times \mathrm{P}\left( \mathcal{A}_{j} \middle| \mathcal{H}_i \cap \boldsymbol{\delta}_i \right) \boldsymbol{f}_{\delta,i}\left( \boldsymbol{\delta}_i \right) \mathrm{d}\boldsymbol{\delta}_i
\end{align}
Here, $\boldsymbol{\eta}_{i,j}$ is a function of the fault vector $\boldsymbol{\delta}_i$, as shown in \eqref{eq-II-B-14}. In addition,
$\varphi\!\left(
\boldsymbol{\beta}\mid\boldsymbol{\mu},\mathbf{C}
\right)$ denotes the Gaussian PDF with mean
$\boldsymbol{\mu}$ and covariance $\mathbf{C}$,
and $f_{\delta,i}$ denotes the PDF of the fault vector
$\boldsymbol{\delta}_i$. Moreover,
\begin{equation}
\label{eq-II-C-5}
\begin{aligned}
&\mathrm{P}\!\left(
    \mathcal{A}_j \mid \mathcal{H}_i \cap \boldsymbol{\delta}_i
\right)
\\
&\quad =
\mathrm{P}\!\left(
    \mathcal{I}\!\left(\hat{\boldsymbol{a}}\right)
    = \boldsymbol{a}+\boldsymbol{\Delta}_j
    \mid \mathcal{H}_i \cap \boldsymbol{\delta}_i
\right),
\end{aligned}
\end{equation}
where the conditional distribution of
$\hat{\boldsymbol{a}}$ is given by
\begin{equation}
\hat{\boldsymbol{a}}
\mid \mathcal{H}_i \cap \boldsymbol{\delta}_i
\sim \mathcal{N}\!\left(
    \boldsymbol{a}
    + \mathbf{S}_{a}\mathbf{F}_{i}\boldsymbol{\delta}_{i},~
    \mathbf{Q}_{\hat{a}\hat{a}}
\right).
\end{equation}
Equation (\ref{eq-II-C-1}) reveals the challenges of this research: the unknown fault vector $\boldsymbol{\delta}_{i}$ affects both the bias $\boldsymbol{\eta}_{i,j}$ and the probabilities of the ambiguity resolution outcomes, yet its distribution is unknown. No assumption should be made on it so that integrity is guaranteed in all cases.

\subsection{Integer Bootstrapping}
\label{sec: 2-D}

Within this work, ambiguity resolution is implemented with the \textit{integer bootstrapping} (IB) estimator, because it provides closed-form expressions for the probabilities of the correct- and incorrect-fix events under the fault-free condition (i.e., $\mathcal{H}_0$) \cite{teunissen1998}. Before using this IB estimator, a decorrelation step is first implemented using the least-squares ambiguity decorrelation adjustment (LAMBDA) technique  \cite{teunissen1995,chang2005, massarweh2025}, which can significantly improve the success rate of integer bootstrapping.

Given $\hat{\boldsymbol{a}}$ and $\mathbf{Q}_{\hat{a}\hat{a}}$, the ambiguities are decorrelated by LAMBDA first. This can be represented by the following admissible (integer-preserving) $Z$-transformation:
\begin{equation}
\label{eq-II-D-1}
\hat{\boldsymbol{z}} = \mathbf{Z}^{\top} \hat{\boldsymbol{a}}, \quad \mathbf{Q}_{\hat{z}\hat{z}} = \mathbf{Z}^{\top} \mathbf{Q}_{\hat{a}\hat{a}} \mathbf{Z} .
\end{equation}
With the integer bootstrapping method, the decorrelated ambiguities are then fixed sequentially: once an ambiguity is rounded to its nearest integer value, the remaining float ambiguities are corrected using their correlation with it, until all ambiguities are fixed. In vector-matrix form, this process can be written as \cite{teunissen1998},
\begin{equation}
\label{eq-II-D-2}
\breve{\boldsymbol{z}} = \lceil \hat{\boldsymbol{z}} + \left( \mathbf{L}^{-1} - \mathbf{I} \right) \left(\hat{\boldsymbol{z}}-\breve{\boldsymbol{z}} \right) \rfloor, \quad
\mathbf{Q}_{\hat{z}\hat{z}} = \mathbf{L} \mathbf{D} \mathbf{L}^{\top}
\end{equation}
where $\lceil \cdot \rfloor$ denotes operation of integer rounding, $\mathbf{L}$ is the unit lower triangular matrix, and the diagonal matrix $\mathbf{D}$ is given as ($k$ is the number of ambiguities)
\begin{equation}
    \mathbf{D} = \mathrm{diag}\left(\sigma_{1}^{2}, \cdots, \sigma_{s|S}^{2}, \cdots, \sigma_{k|K}^{2} \right).
\end{equation}
Here, $\sigma_{s|S}^{2}$ represents the conditional variance of the $s$-th ambiguity given that the prior ambiguities in the set $S=\{1,\cdots,s-1\}$ have been fixed. LAMBDA decorrelation approximately orders the ambiguities so that those with smaller conditional variances are fixed first. Finally, the fixed ambiguity vector $\breve{\boldsymbol{a}}$ is recovered as  
$\breve{\boldsymbol{a}} = \mathbf{Z}^{-\top} \breve{\boldsymbol{z}}$.

Under the fault-free hypothesis $\mathcal{H}_{0}$, the success rate of integer bootstrapping is \cite{teunissen1998}
\begin{equation}
\label{eq-II-D-6}
\mathrm{P}\left( \mathcal{A}_{0} \right) = \prod_{s=1}^{k}\left[2\Phi \left( \frac{1}{2\sigma_{s|S}} \right)-1 \right]
\end{equation}
and the probability of an incorrect-fix event is
\begin{equation}
\begin{aligned}
\mathrm{P}\left( \mathcal{A}_{j} \right) &=\mathrm{P}\left( \breve{\boldsymbol{a}} = \boldsymbol{a} + \boldsymbol\Delta_{j} \right) = \mathrm{P}\left( \breve{\boldsymbol{z}} = \boldsymbol{z} + \mathbf{Z}^{\top} \boldsymbol\Delta_{j} \right)\\
&= \prod_{s=1}^{k}\bigg[\Phi \left( \frac{1-2\boldsymbol{l}_{s}^{\top}\mathbf{Z}^{\top} \boldsymbol\Delta_{j} }{2\sigma_{s|S}} \right)  \\
&\qquad\quad + \Phi \left( \frac{1+2\boldsymbol{l}_{s}^{\top}\mathbf{Z}^{\top} \boldsymbol\Delta_{j} }{2\sigma_{s|S}} \right) -1 \bigg]
\end{aligned}
\label{eq-II-D-7}
\end{equation}
where $\Phi$ is the cumulative distribution function (CDF) of a standard normal distribution $\mathcal{N}(0,1)$, and $\boldsymbol{l}_{s}$ is the $s$-th column of unit upper triangular matrix $(\mathbf{L}^{-1})^{\top}$. However,  under any other hypothesis $\mathcal{H}_i$ with $i>0$, no closed-form expression for the probabilities of correct- and incorrect-fix events is available, because $\hat{\boldsymbol{a}}$ is biased by the unknown fault vector $\boldsymbol{\delta}_i$. For later use, we write the IB estimator and its fault-free PMF in functional form:
\begin{equation}
\label{eq-II-D-8}
\breve{\boldsymbol{a}} = \mathcal{I}_{\mathrm{IB}} \left(\hat{\boldsymbol{a}}, \mathbf{Q}_{\hat{a}\hat{a}} \right), ~~
\mathrm{P}\left( \mathcal{A}_{j} \right) = \mathcal{P}_{\mathrm{IB}}\left( \mathbf{Q}_{\hat{a}\hat{a}}, \boldsymbol\Delta_{j} \right)
\end{equation}
both of which follow directly from (\ref{eq-II-D-1})--(\ref{eq-II-D-7}). The second function is valid only when the float ambiguity vector $\hat{\boldsymbol{a}}$ is an \emph{unbiased} estimate.

\section{Integrity Monitoring for GNSS Carrier-Phase Positioning with Ambiguity Resolution}\label{sec3}

We develop the proposed integrity monitoring method for GNSS carrier-phase positioning in this section. First, Section~\ref{sec3-ov} gives an overview. Section~\ref{sec3-hyp} determines the list of measurement-fault hypotheses that need to be monitored. Section~\ref{sec3-float} computes the fault-tolerant float solutions. Section~\ref{sec3-fix} then computes the fixed solutions. The fault detector is introduced in  Section~\ref{sec3-fd}, and we derive the protection levels in Section~\ref{sec3-pl}. Section~\ref{sec3-cand} determines the incorrect-fix events to be monitored, and Section~\ref{sec3-par} selects the ambiguities to be fixed.

\subsection{Overview of the Proposed Approach}\label{sec3-ov}

\textbf{Objective.} The proposed integrity monitoring method aims to protect GNSS carrier-phase positioning against measurement faults and incorrect ambiguity resolution. Its central tasks are (a) detecting faults and (b) evaluating the protection levels. For brevity, we focus on one position coordinate $x_q$ ($q=1,2,3$ for east, north, and up in turn), and the same procedure applies to the others. Note that the subscript $q$ may be dropped hereafter whenever there is no ambiguity. Let $\mathrm{I}_{\mathrm{REQ}}$ denote the total integrity risk requirement. It applies to the loss of integrity (LOI) event in any of the three coordinates:
\begin{equation}
\label{eq-III-A-1}
\mathrm{P}_{\mathrm{LOI}} = \mathrm{P}\left( \bigcup\nolimits_{q=1}^{3} \left\{ \lvert \breve{x}_{q,0} - x_q \rvert > \ell_q \right\} \cap \boldsymbol{y} \in \mathbb{C} \right) \leq \IREQ
\end{equation}
where $\mathrm{P}_{\mathrm{LOI}}$ is the probability of loss of integrity (LOI), $\breve{x}_{q,0}$ is the all-in-view position solution output to the user, with all, a subset, or none of the ambiguities fixed. Here, the last case indicates the float solution; see Section~\ref{sec3-fix}. In \eqref{eq-III-A-1}, $\mathbb{C}$ represents the set of measurement vectors that are deemed consistent by the fault detector (Section~\ref{sec3-fd}). Instead of solving \eqref{eq-III-A-1} directly, the integrity risk budget $\mathrm{I}_{\mathrm{REQ}}$ is allocated to the three coordinates, with 
\begin{equation}
    \sum\nolimits_{q=1}^{3} \mathrm{I}_{\mathrm{REQ},q} =\mathrm{I}_{\mathrm{REQ}}.
\end{equation}
The protection level $\ell$ for the $q$-th coordinate is associated with the probability of LOI in this direction, i.e.,
\begin{equation}
\label{eq-III-A-2}
\mathrm{P}_{\mathrm{LOI},q} = \mathrm{P}\left( \lvert \breve{x}_{q,0} - {x}_q\rvert > \ell_q \cap  \boldsymbol{y} \in \mathbb{C} \right) \leq \mathrm{I}_{\mathrm{REQ},q}
\end{equation}
This inequality is solved in Section~\ref{sec3-pl} to determine the protection level such that \eqref{eq-III-A-2} is satisfied. The objective of this paper is to establish a fault detector and to derive the associated protection level.

\textbf{Inputs.} Similar to ARAIM \cite{blanch2015}, the algorithm requires three types of inputs: (a) the measurement vector $\boldsymbol{y}$ built from the receiver outputs (pseudorange, carrier phase, and ephemeris) and, if applicable, the correction products; (b) the measurement models (\ref{eq-II-A-1}) and (\ref{eq-II-A-2}), where $\mathbf{Q}_{yy}$ and the prior fault probabilities are determined offline using long-term historical data (the integrity support data); and (c) the performance requirements, i.e., $\mathrm{I}_{\mathrm{REQ}}$ and the false alert budget $\mathrm{P}_{\mathrm{FA}}$. The false alert budget is a constraint for the design of the fault detector to prevent excessive alarms that would degrade operation continuity of the system.

\begin{figure}[!t]
\centering
\includegraphics[width=2.8in]{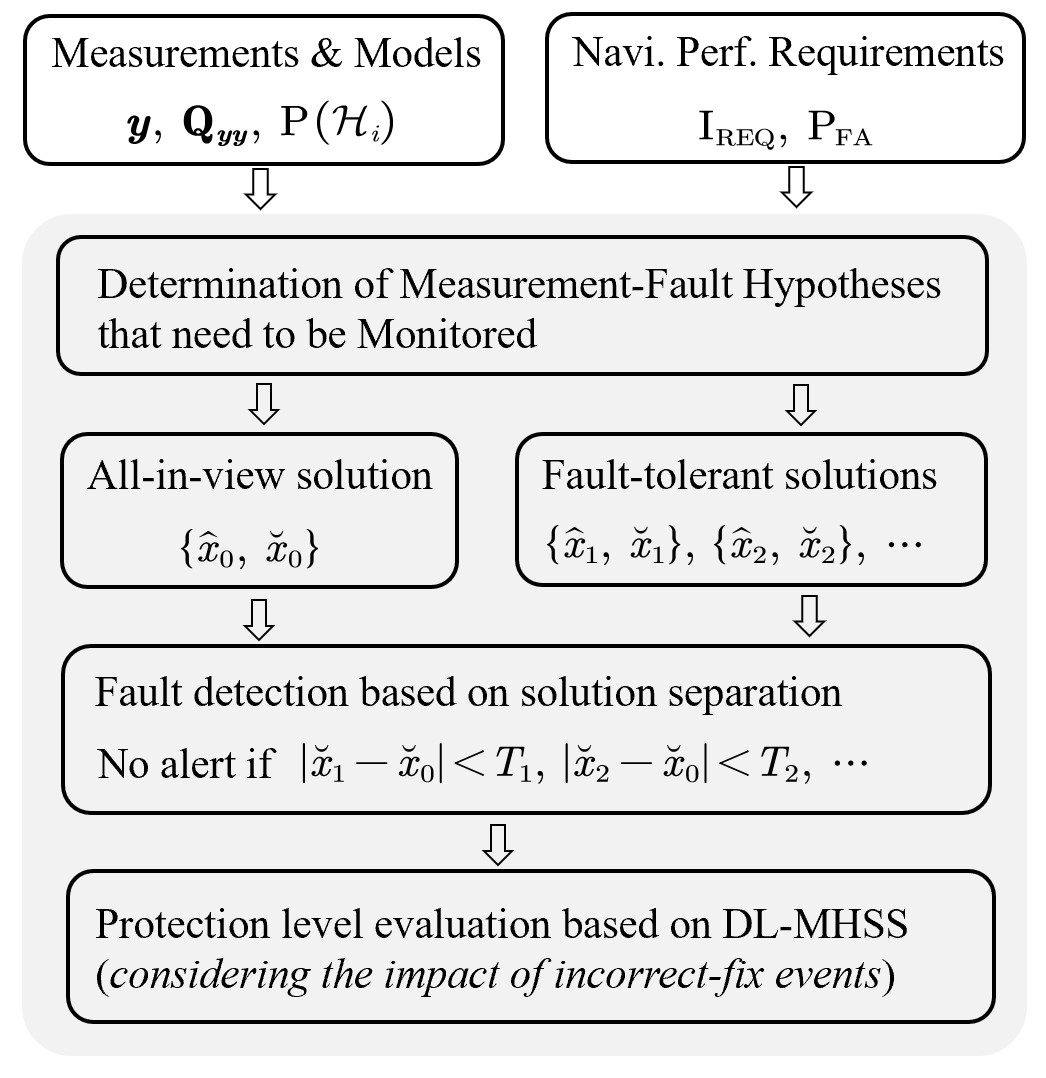}
\caption{Overview of the proposed DL-MHSS integrity monitoring algorithm for GNSS carrier-phase positioning.}
\label{fig_framework}
\end{figure}

\textbf{Architecture.} \textbf{Fig.~\ref{fig_framework}} presents the flow diagram of the proposed algorithm. First, a list of the measurement-fault hypotheses that need to be monitored is determined. For each, a fault-tolerant float solution is computed using the measurements that are healthy under that hypothesis, and a fixed solution is also generated by fixing all or a subset of ambiguities. Fault detection then compares each fault-tolerant solution with the all-in-view solution. If no alert is raised, the protection level is evaluated while taking the integrity risk from each incorrect-fix event into account. The algorithm is called \emph{dual-layer} MHSS (\textbf{DL-MHSS}). The first-layer hypotheses $\mathcal{H}_i$ describe the health or fault status of the measurements. The second-layer hypotheses $\mathcal{A}_{i,j}$ describe the correct- or incorrect-fix events of the fault-tolerant solution designed for $\mathcal{H}_i$. This algorithm does not rely on any assumption of the probability density of the measurement fault $\boldsymbol{\delta}_i$. In addition, the probabilities of the second-layer events are always evaluated for a fault-tolerant solution under the associated hypothesis $\mathcal{H}_i$. This addresses the two challenges identified in Section~\ref{sec: 2-B}.

\subsection{Determination of the Measurement-Fault Hypotheses to be Monitored}

\label{sec3-hyp}

The measurement vector $\boldsymbol{y}$ in \eqref{eq-II-A-1} collects the code- and carrier-phase observations of $n_s$ satellites. Let $\boldsymbol{y}_s$ be the vector of the measurements from satellite $s$ over the exposure time interval of the estimator. In this work, $\boldsymbol{y}_s$ is treated as a whole when modeling faults. The fault sources that may affect it are listed in Table~\ref{tab:faults}. A satellite $s$ is said to be \emph{faulted} if any event in Table~\ref{tab:faults} affects any entry in $\boldsymbol{y}_s$. In this case, all the observations in $\boldsymbol{y}_s$ are considered as faulted. Let $\bar{\mathcal{S}}_s$ and $\mathcal{S}_s$ denote the events that satellite $s$ is faulty and healthy, respectively, and let $\mathrm{P}_{\mathrm{sat},s}$ be the prior probability of $\bar{\mathcal{S}}_s$.

\begin{table}[!t]
\caption{Fault Sources for GNSS Precise Positioning}
\label{tab:faults}
\centering
\footnotesize
\begin{tabular}{|l|l|}
\hline
Sources & Failure Types \\
\hline
\multirow{3}{*}{\begin{tabular}[c]{@{}l@{}}Receiver\\measurements\end{tabular}}
 & Heavy multipath or NLOS reception \\
 & Undetected cycle slips \\
 & Ionospheric scintillation \\
\hline
\multirow{3}{*}{\begin{tabular}[c]{@{}l@{}}Correction\\products\end{tabular}}
 & Erroneous orbit or clock products \\
 & Erroneous satellite code/phase bias products \\
 & Erroneous troposphere or ionosphere products \\
\hline
\end{tabular}
\end{table}

A fault hypothesis $\mathcal{H}_i$ specifies which satellites are faulted. For each hypothesis $\mathcal{H}_i$, it is associated with a set $\mathbb{F}_i \subseteq \{1, \cdots, n_s\}$ of faulted satellites; $\mathcal{H}_0$, with $\mathbb{F}_0 = \emptyset$, is the fault-free hypothesis. Under $\mathcal{H}_i$, the matrix $\mathbf{F}_i$ selects all the entries $\boldsymbol{y}$ that belong to the satellites in $\mathbb{F}_i$. Under the assumption that satellite faults are independent of each other, the prior probability of $\mathcal{H}_i$ is given as
\begin{equation}
\PH{i} = \prod_{s \in \mathbb{F}_i} \mathrm{P}_{\mathrm{sat},s} \prod_{s \notin \mathbb{F}_i} \left( 1 - \mathrm{P}_{\mathrm{sat},s} \right) .
\end{equation}
Fault sources that affect several satellites simultaneously can be included as additional independent events, and the prior probabilities of the hypotheses are then calculated by considering all independent events. This has been well discussed in ARAIM \cite{blanch2015}.

It is neither necessary nor practical to monitor all the hypotheses. Only a subset of them needs to be monitored. For each \emph{monitored} hypothesis, a fault-tolerant solution is computed, and a fault detection test is constructed using the difference between this fault-tolerant solution and the all-in-view one. These two steps are not needed by those \emph{unmonitored} hypotheses. \emph{The list of monitored hypotheses}
\begin{equation}
\{\mathcal{H}_i ~|~ i=1,2,\cdots,N_{\mathrm{H}}\}
\end{equation}
is determined such that 
\begin{equation}
\label{eq-III-B-2}
\mathrm{P}_{\mathrm{H},\NM}  = 1 - \PH{0} - \sum_{i=1}^{N_{\mathrm{H}}} \PH{i} \leq \mathrm{P_{H,thr}}
\end{equation}
where $\mathrm{P_{H,NM}}$ is the total probability of the unmonitored hypotheses, and $\mathrm{P_{H,thr}}$ is a predefined fraction of $\mathrm{I_{REQ}}$. We adopt the following approach to determine a list of the monitored hypotheses: the \emph{observable} hypotheses are examined in a descending order of prior probability, and we increase $N_\mathrm{H}$ until \eqref{eq-III-B-2} holds. Note that a hypothesis $\mathcal{H}_i$ is said to be \emph{observable} when the position vector can be estimated using only the measurements that are healthy under $\mathcal{H}_i$. Other methods may also be used to determine the list of monitored hypotheses, and they will not affect the subsequent derivations.

\subsection{All-In-View and Fault-Tolerant Float Solutions}\label{sec3-float}

For $i=0$, the all-in-view float solution is computed using the whole measurement vector $\boldsymbol{y}$. The float solution and the associated covariance are given in \eqref{eq-II-B-1} and \eqref{eq-II-B-4}. For a monitored hypothesis $\mathcal{H}_i$ with $1\leq i\leq N_{\mathrm{H}}$, the fault-tolerant float solution is given as
\begin{equation}
\label{eq-III-C-1}
\left[ \begin{matrix}	\hat{\boldsymbol{a}}_{i}\\	\hat{\boldsymbol{b}}_{i}\\\end{matrix} \right] =\left[ \begin{matrix}	\mathbf{Q}_{\hat{a}\hat{a},i}&		\mathbf{Q}_{\hat{a}\hat{b},i}\\	\mathbf{Q}_{\hat{b}\hat{a},i}&		\mathbf{Q}_{\hat{b}\hat{b},i}\\\end{matrix} \right] \left[ \begin{matrix}	\mathbf{A}_{i}^{\top} \mathbf{W}_{i}\\	\mathbf{B}_{i}^{\top} \mathbf{W}_{i}\\\end{matrix} \right] \boldsymbol{y},
\end{equation}
and the covariance is 
\begin{equation}
\label{eq-III-C-2}
\mathbf{P}_i = \left[ \begin{matrix}	\mathbf{Q}_{\hat{a}\hat{a},i}&		\mathbf{Q}_{\hat{a}\hat{b},i}\\	\mathbf{Q}_{\hat{b}\hat{a},i}&		\mathbf{Q}_{\hat{b}\hat{b},i}\\\end{matrix} \right] = \left[ \begin{matrix}	\mathbf{A}_{i}^{\top}\mathbf{W}_{i}\mathbf{A}_{i}&		\mathbf{A}_{i}^{\top}\mathbf{W}_{i}\mathbf{B}_{i}\\	\mathbf{B}_{i}^{\top}\mathbf{W}_{i}\mathbf{A}_{i}&		\mathbf{B}_{i}^{\top}\mathbf{W}_{i}\mathbf{B}_{i}\\\end{matrix} \right] ^{-1}
\end{equation}
where $\mathbf{W}_{i}$ denotes a weighting matrix designed to remove the impact of the measurements that are assumed faulted under hypothesis $\mathcal{H}_i$. It is written as
\begin{equation}
\label{eq-III-C-3}
\mathbf{W}_{i} = \mathbf{E}_{i} \mathbf{Q}_{yy}^{-1} \mathbf{E}_{i}^{\top}, \qquad
\mathbf{E}_{i} = \mathbf{I} - \mathbf{F}_{i} \mathbf{F}_{i}^{\top}
\end{equation}
i.e., if the $r$-th measurement in $\boldsymbol{y}$ is faulted, the $r$-th row and column of $\mathbf{W}_{i}$ are zeroed out. Here, $\mathbf{F}_{i}$ is a matrix specifying which measurements are faulted, as defined in \eqref{eq-II-A-2}. Some states in $\boldsymbol{a}$ or $\boldsymbol{b}$ may then become unobservable. For example, if the observations of a satellite are removed under $\mathcal{H}_i$, then the ambiguities of that satellite cannot be estimated. Removing the columns associated with the unobservable states from $\mathbf{A}$ and $\mathbf{B}$ gives $\mathbf{A}_i$ and $\mathbf{B}_i$.

Since the faulty measurements are excluded, the fault-tolerant float solution in \eqref{eq-III-C-1} is \textit{unbiased} under $\mathcal{H}_i$:
\begin{equation}
\label{eq-III-C-6}
\mathcal{H} _i: \left[ \begin{matrix}	\hat{\boldsymbol{a}}_i\\	\hat{\boldsymbol{b}}_i\\\end{matrix} \right] \sim \mathcal{N} \left( \left[ \begin{matrix}	\boldsymbol{a}_i\\	\boldsymbol{b}_i\\\end{matrix} \right],  \left[ \begin{matrix}	\mathbf{Q}_{\hat{a}\hat{a},i}&		\mathbf{Q}_{\hat{a}\hat{b},i}\\	\mathbf{Q}_{\hat{b}\hat{a},i}&		\mathbf{Q}_{\hat{b}\hat{b},i}\\\end{matrix} \right] \right) .
\end{equation}

For later use, the float solution is written compactly as a linear combination of $\boldsymbol{y}$:
\begin{equation}
\hat{\boldsymbol{a}}_i = \mathbf{S}_{a,i} \boldsymbol{y}, \quad \hat{\boldsymbol{b}}_i = \mathbf{S}_{b,i} \boldsymbol{y} .
\end{equation}
The float solution for the $q$-th position coordinate and its variance can also be written compactly as
\begin{equation}
\label{eq-III-C-7}
\hat{x}_{i} = \boldsymbol{s}_{i}^{\top} \boldsymbol{y}, \quad \hat{\sigma}_{i}^2 = \boldsymbol{s}^{\top}_{i} \mathbf{Q}_{yy} \boldsymbol{s}_{i}
\end{equation}
where $\boldsymbol{s}_{i}$ is a column vector extracted from \eqref{eq-III-C-1}.

\medskip
\noindent\textbf{Remark 1.} The partition of the unknown parameters into $\boldsymbol{a}_i$ and $\boldsymbol{b}_i$ is not unique: any ambiguities that are not to be fixed can equivalently be included in $\boldsymbol{b}_i$ as real-valued parameters. This partition affects neither the float solution \eqref{eq-III-C-1} nor its covariance \eqref{eq-III-C-2}; it only regroups their entries. This property will be exploited in Sections \ref{sec3-fix} and \ref{sec3-par} to treat full and partial ambiguity resolution in a unified manner.  \textit{And more generally, the ambiguities can first be reparameterized by an admissible (invertible and integer-preserving) transformation}, such as the $Z$-transformation in \eqref{eq-II-D-1}, and then partitioned. Since the transformation is invertible, the float solution of the other parameters is unchanged, and some of the transformed ambiguities, which are integer combinations of the original ones, can be selected for fixing.

\subsection{All-In-View and Fault-Tolerant Fixed Solutions}\label{sec3-fix}

For each hypothesis $\mathcal{H}_i$ with $ 0\leq i \leq N_{\mathrm{H}}$, the fixed solution is obtained by fixing either all the ambiguities in $\hat{\boldsymbol{a}}_i$ or a subset of them or of their integer combinations (Remark~1). The former case is called a full ambiguity resolution (FAR) and the latter two cases are called partial ambiguity resolution (PAR). The selection of the subset of ambiguities under PAR will be discussed in Section~\ref{sec3-par}. The primary motivation of partial ambiguity resolution is to enhance navigation integrity.

These cases can be treated in a unified manner using Remark 1: i.e., the ambiguities that are not to be fixed are included in $\boldsymbol{b}_i$ as real-valued variables. Hereafter, $\boldsymbol{a}_i$ collects only the ambiguities that are to be fixed, which may be integer combinations of the original ambiguities, $\boldsymbol{b}_i$ collects all the remaining unknowns, and $\mathbf{A}_i$,  $\mathbf{B}_i$, $\mathbf{S}_{a,i}$,  $\mathbf{S}_{b,i}$, and the blocks of the covariance matrix in \eqref{eq-III-C-2} are partitioned accordingly. Full ambiguity resolution (FAR) corresponds to the special case where $\boldsymbol{a}_i$  includes all the observable ambiguities. For both FAR and PAR, the fault-tolerant fixed solution under $\mathcal{H}_i$ is
\begin{equation}
\breve{\boldsymbol{b}}_i=\hat{\boldsymbol{b}}_i-\mathbf{Q}_{\hat{b}\hat{a},i}\mathbf{Q}_{\hat{a}\hat{a},i}^{-1} \left( \hat{\boldsymbol{a}}_i-\breve{\boldsymbol{a}}_i \right),
\label{eq: fixed_b}
\end{equation}
where the fixed ambiguity vector is given by
\begin{equation}
\breve{\boldsymbol{a}}_i=\mathcal{I}_{\mathrm{IB}} \left(\hat{\boldsymbol{a}}_i, ~\mathbf{Q}_{\hat{a}\hat{a},i} \right),
\end{equation}
as defined in \eqref{eq-II-D-8}.

Since the fault-tolerant float solution is unbiased under its own hypothesis, the fault-tolerant fixed solution can be written under $\mathcal{H}_i$ as
\begin{equation}
\mathcal{H}_i: ~\breve{\boldsymbol{b}}_i=\boldsymbol{b}+\mathbf{Q}_{\hat{b}\hat{a},i}\mathbf{Q}_{\hat{a}\hat{a},i}^{-1} \boldsymbol\Delta_i+\breve{\boldsymbol{\epsilon}}_{b,i},
\label{eq: fault-tolerant-fixed-solution}
\end{equation}
where $\boldsymbol\Delta_i=\breve{\boldsymbol{a}}_i-\boldsymbol{a}_i$ is the ambiguity offset of the solution associated with $\mathcal{H}_i$, and 
\begin{equation}
\breve{\boldsymbol{\epsilon}}_{b,i} = \left(\mathbf{S}_{b,i} - \mathbf{Q}_{\hat{b}\hat{a},i}\mathbf{Q}_{\hat{a}\hat{a},i}^{-1}\mathbf{S}_{a,i}\right) \boldsymbol{\varepsilon},
\end{equation}
represents the noise component of the fixed solution, with covariance
\begin{equation}
\mathbf{Q}_{\breve{b}\breve{b},i} = \mathbf{Q}_{\hat{b}\hat{b},i} - \mathbf{Q}_{\hat{b}\hat{a},i}\mathbf{Q}_{\hat{a}\hat{a},i}^{-1} \mathbf{Q}_{\hat{a}\hat{b},i}.
\end{equation}
In \eqref{eq: fault-tolerant-fixed-solution}, $\boldsymbol{\Delta}_i$ is a discrete random variable. Let $\mathcal{A}_{i,j}$ denote the event $\boldsymbol\Delta_i=\boldsymbol\Delta_{i,j}$, in which $\boldsymbol\Delta_{i,0}=\boldsymbol{0}$ corresponds to the correct-fix event. Since $\hat{\boldsymbol{a}}_i$ is unbiased under $\mathcal{H}_i$, the probability of $\mathcal{A}_{i,j}$ is available in closed form: 
\begin{equation}
\PA{i}{j} \triangleq \mathrm{P}\left( \mathcal{A}_{i,j} \middle| \mathcal{H}_{i} \right) = \mathcal{P}_{\mathrm{IB}}\left( \mathbf{Q}_{\hat{a}\hat{a},i}, ~\boldsymbol{\Delta}_{i,j} \right),
\label{eq: prob_A_i_j}
\end{equation}
as defined in \eqref{eq-II-D-8}. Note that \eqref{eq: prob_A_i_j} requires the ambiguities that are to be fixed (and the transformation in Remark~1, if any) to be selected based only on the covariance of the float solution and \emph{not} on the observed values of the float ambiguities. In this case,  $\hat{\boldsymbol{a}}_i$ is an unbiased estimate under $\mathcal{H}_i$, satisfying the condition for \eqref{eq-II-D-8}.  By contrast, a selection rule that depends on the observed values of the float ambiguities can make the distribution of $\hat{\boldsymbol{a}}_i$ become a conditional distribution and make the PMF in \eqref{eq: prob_A_i_j} invalid.

As shown in Lemma 1 in the Appendix \ref{appendix-A}, the noise component $\breve{\boldsymbol{\epsilon}}_{b,i}$ in \eqref{eq: fault-tolerant-fixed-solution} is independent of $\boldsymbol\Delta_i$ for both FAR and PAR. Therefore, under the joint hypothesis $\mathcal{H}_i\cap\mathcal{A}_{i,j}$, the fixed position solution $\breve{x}_i$ is distributed as
\begin{equation}
\label{eq-III-D-6}
    \mathcal{H}_i\cap\mathcal{A}_{i,j}: ~\breve{x}_i \sim \mathcal{N} \left( x+\boldsymbol{\lambda}_i^{\top} \boldsymbol\Delta_{i,j}, ~\breve{\sigma}_{i}^2 \right)
\end{equation}
where the vector $\boldsymbol{\lambda}_i$ maps the ambiguity offset into the position domain
\begin{equation}
\boldsymbol{\lambda}_i^{\top} = \boldsymbol{e}_{q}^{\top} \mathbf{Q}_{\hat{b}\hat{a},i} \mathbf{Q}_{\hat{a}\hat{a},i}^{-1}.
\end{equation}
Here, $\boldsymbol{e}_{q}$ is the selection vector that is used to extract the $q$-th position coordinate from $\boldsymbol{b}_i$. The variance $\breve{\sigma}_{i}^2$  is
\begin{equation}
\breve{\sigma}_{i}^2 = \boldsymbol{e}_{q}^{\top}  \mathbf{Q}_{\breve{b}\breve{b},i}  \boldsymbol{e}_{q}.
\end{equation}

For later use, the fixed position solution is also written as a linear combination of $\boldsymbol{y}$. Substituting $\hat{\boldsymbol{a}}_i=\mathbf{S}_{a,i}\boldsymbol{y}$ and $\hat{\boldsymbol{b}}_i=\mathbf{S}_{b,i}\boldsymbol{y}$ into \eqref{eq: fixed_b} yields
\begin{equation}
\breve{x}_{i} = \breve{\boldsymbol{s}}_{i}^{\top}\boldsymbol{y}+\boldsymbol{\lambda}_{i}^{\top}\breve{\boldsymbol{a}}_i
\label{eq: x_is_linear_combination_of_y}
\end{equation}
with 
\begin{equation}
\breve{\boldsymbol{s}}_{i}^{\top} = \boldsymbol{e}_q^{\top}\left(\mathbf{S}_{b,i} - \mathbf{Q}_{\hat{b}\hat{a},i}\mathbf{Q}_{\hat{a}\hat{a},i}^{-1}\mathbf{S}_{a,i}\right).
\label{eq: breve_s_i}
\end{equation}
Note that here, $\breve{\boldsymbol{a}}_i$ is also a function of $\boldsymbol{y}$, and is therefore a random variable. 

\medskip
\noindent\textbf{Remark 2}. \emph{Float solution is a special case of PAR}. If $\boldsymbol{a}_i$ is empty, i.e., no ambiguity is selected for fixing, then the fixed solution in \eqref{eq: fixed_b} reduces to the float solution $\breve{\boldsymbol{b}}_i=\hat{\boldsymbol{b}}_i$. Accordingly, the vector $\breve{\boldsymbol{s}}_i$ in \eqref{eq: breve_s_i} and the variance of $\breve{x}_i$ reduce to
\begin{equation}
\label{eq: fix-float}
\breve{\boldsymbol{s}}_i=\boldsymbol{s}_i, \qquad \breve{\sigma}_i^2=\hat{\sigma}_i^2=\boldsymbol{s}_i^{\top}\mathbf{Q}_{yy}\boldsymbol{s}_i
\end{equation}
with $\boldsymbol{s}_i$ given in \eqref{eq-III-C-7}. The float solution can therefore be regarded as a special case of PAR. Hereafter, we use $\breve{x}_i$, $\breve{\sigma}_i$, and $\breve{\boldsymbol{s}}_i$ for the position solution under $\mathcal{H}_i$ regardless of how many ambiguities are fixed, including none (float) and all (FAR). Which ambiguities are included in $\boldsymbol{a}_i$, i.e., are to be fixed, is determined in Section~\ref{sec3-par} with PAR.

\subsection{Fault Detection Based on Solution Separation}\label{sec3-fd}

For each monitored hypothesis $\mathcal{H}_i$ with $1\leq i \leq N_{\mathrm{H}}$, the solution separation test statistic for the $q$-th coordinate is (the subscript $q$ is dropped)
\begin{equation}
\label{eq-fd-1}
d_i = \breve{x}_i - \breve{x}_0
\end{equation}
where $\breve{x}_i$ and $\breve{x}_0$ may each be a fixed solution or a float solution, the latter being the special case of PAR noted in Remark~2. The consistency set is defined as
\begin{equation}
\label{eq-fd-2}
\mathbb{C}=\left\{ \boldsymbol{y} \,\middle|\, \lvert d_i \rvert \leq T_i, \ \forall 1\leq i\leq N_{\mathrm{H}} \right\}
\end{equation}
where $T_i$ is the test threshold; a fault alert is raised if any test in \eqref{eq-fd-2} fails (for any coordinate). The thresholds are determined such that the true false alert probability does not exceed the target value, 
\begin{equation}
\label{eq: P_FA_requirement}
\mathrm{P}_{\mathrm{FA}}^{\mathrm{true}} = \mathrm{P}\left( \bigcup_{q=1}^{3}\bigcup_{i=1}^{N_{\mathrm{H}}} \left\{ \lvert d_{i,q} \rvert > T_{i,q} \right\} \,\middle|\, \mathcal{H}_0 \right) \leq \mathrm{P}_{\mathrm{FA}}.
\end{equation}
For each coordinate $q$, the thresholds are determined based on the false alert budget $\mathrm{P}_{\mathrm{FA},q}$ allocated to this position coordinate as follows.

Based on \eqref{eq: x_is_linear_combination_of_y}, the test statistic is written as
\begin{equation}
\label{eq: def_of_test_statistic}
    d_i = \left(\breve{\boldsymbol{s}}_{i}^{\top}-\breve{\boldsymbol{s}}_{0}^{\top}\right)\boldsymbol{y}+\boldsymbol{\lambda}_{i}^{\top}\breve{\boldsymbol{a}}_i-\boldsymbol{\lambda}_{0}^{\top}\breve{\boldsymbol{a}}_0.
\end{equation}
As shown above, the test statistic is affected not only by the measurement noise but also by possible incorrect-fix events of both $\breve{x}_i$ and $\breve{x}_0$. Therefore, $\mathrm{P}_{\mathrm{FA},q}$ is split into a noise part and an ambiguity part, 
\begin{equation}
\mathrm{P}_{\mathrm{FA},q}=\mathrm{P}_{\mathrm{FA},q}^{\mathrm{n}}+\mathrm{P}_{\mathrm{FA},q}^{\mathrm{a}}
\end{equation}
where $\mathrm{P}_{\mathrm{FA},q}^{\mathrm{n}}$ accounts for the first term in \eqref{eq: def_of_test_statistic} and $\mathrm{P}_{\mathrm{FA},q}^{\mathrm{a}}$ accounts for the effect of incorrect-fix events. As derived in Appendix \ref{appendix-F}, the threshold is given as
\begin{equation}
\label{eq-fd-3}
T_i = Q^{-1}\left( \frac{\mathrm{P}_{\mathrm{FA},q}^{\mathrm{n}}}{2 N_{\mathrm{H}}} \right) \sigma_{ss,i} + \alpha_i + \alpha_0
\end{equation}
where $N_{\mathrm{H}}$ denotes the number of monitored hypotheses, $\sigma_{ss,i}$ is the standard deviation of $d_i$ under $\mathcal{H}_0$ when both solutions are correctly fixed, 
\begin{equation}
\label{eq-fd-4}
\sigma_{ss,i}^{2} = \left( \breve{\boldsymbol{s}}_{i} - \breve{\boldsymbol{s}}_{0} \right)^{\top} \mathbf{Q}_{yy} \left( \breve{\boldsymbol{s}}_{i} - \breve{\boldsymbol{s}}_{0} \right),
\end{equation}
and 
\begin{equation}
    Q(u)=\frac{1}{\sqrt{2\pi}}\int_{u}^{\infty} \exp\left(-\frac{t^2}{2}\right)dt
\end{equation}
with $Q^{-1}(u)$ being its inverse. The variable $\alpha_i$ accounts for the solution bias caused by incorrect fixes of $\breve{x}_i$, for $0\leq i \leq N_{\mathrm{H}}$. By evenly allocating  $\mathrm{P}_{\mathrm{FA},q}^{\mathrm{a}}$ to the $N_\mathrm{H}+1$ hypotheses, $\alpha_i$ is chosen as the smallest value satisfying its allocation:
\begin{equation}
\label{eq-fd-alpha}
\alpha_i = \min \Bigl\{ \alpha: \sum_{j=1}^{N_{\mathrm{A},i}} \mathbbm{1}\left(\lvert \boldsymbol{\lambda}_i^{\top}\boldsymbol{\Delta}_{i,j} \rvert > \alpha\right) \PA{i}{j} \leq \mathrm{P}_{\mathrm{FA},q,i}^{\mathrm{a}} \Bigr\}
\end{equation}
with the definition
\begin{equation}
\mathrm{P}_{\mathrm{FA},q,i}^{\mathrm{a}}\triangleq\frac{\mathrm{P}_{\mathrm{FA},q}^{\mathrm{a}}}{N_{\mathrm{H}}+1} -\frac{\mathrm{P}_{\mathrm{FA},q}}{\mathrm{P}_{\mathrm{FA}}}\mathrm{P}_{\mathrm{A},\NM,i}
\end{equation}
where $\mathbbm{1}(\cdot)$ denotes the indicator function, $\mathrm{P}_{\mathrm{FA}}$ is the total false alert budget, and $\boldsymbol{\lambda}_i$ is given in Section~\ref{sec3-fix}. Here, \emph{the list of monitored incorrect-fix events}
\begin{equation}
\label{eq: monitored_incorrect_fix}
    \{\mathcal{A}_{i,j} ~|~ j=1, 2,\cdots,N_{\mathrm{A},i} \}   
\end{equation}
where $\mathcal{A}_{i,j}$ denotes the event $\boldsymbol{\Delta}_{i}=\boldsymbol{\Delta}_{i,j}$, is determined in 
Section~\ref{sec3-cand}, together with their probabilities $\PA{i}{j}$ and the probability of unmonitored events $\mathrm{P}_{\mathrm{A},\NM,i}$. As proved in Appendix~\ref{appendix-F}, the thresholds in \eqref{eq-fd-3} ensure that the requirement in \eqref{eq: P_FA_requirement} holds.

\medskip
\noindent \textbf{Remark 3}. Equation \eqref{eq-fd-4} holds for any combination of fixed and float solutions, and also for any selection of the ambiguities to be fixed. For sequential estimators such as Kalman filtering, however, $\mathbf{Q}_{yy}$ and $\breve{\boldsymbol{s}}_i$ are rarely formed explicitly. In Appendix \ref{appendix-E}, we derive a method to evaluate $\sigma_{ss,i}^{2}$ using only the covariances of the float solutions, i.e.,  $\mathbf{P}_0$ and $\mathbf{P}_i$, as given in \eqref{eq-III-C-2}.

\subsection{Evaluation of the Protection Levels}\label{sec3-pl}
 
If no fault alert is raised, the protection level (PL) is then evaluated. Following \eqref{eq-III-A-1}, let the event $\mathrm{HMI}$ denote the union of the LOI events in three coordinates
\begin{equation}
     \bigcup\nolimits_{q=1}^{3} \left\{ \lvert \breve{x}_{q,0} - x_q \rvert > \ell_q \right\} \cap \boldsymbol{y} \in \mathbb{C},
\end{equation}
where $\mathrm{HMI}$ represents hazardous misleading information. By the law of total probability and using the definition of integrity risk in \eqref{eq-III-A-1}, we have
\begin{equation}
\label{eq-III-F-2}
    \mathrm{P}_{\mathrm{LOI}} \leq  \sum_{i=0}^{N_\mathrm{H}} \PH{i}\mathrm{P}\left(\mathrm{HMI} |\mathcal{H}_i\right) +\mathrm{P_{H,NM}}
\end{equation}
where $\mathrm{P}_{\mathrm{H},\NM}$ is the total probability of the unmonitored hypotheses, as given in \eqref{eq-III-B-2}. For the fault-free hypothesis $i=0$ and each monitored hypothesis $1 \leq i \leq N_\mathrm{H}$, taking all correct- and incorrect-fix events into account yields
\begin{equation}
\label{eq-III-F-3}
    \mathrm{P}\left(\mathrm{HMI} |\mathcal{H}_i\right) \leq \sum_{j=0}^{N_{\mathrm{A},i}}\PA{i}{j}\mathrm{P}\left(\mathrm{HMI} |\mathcal{H}_i\cap\mathcal{A}_{i,j}\right) + \mathrm{P}_{\mathrm{A},\NM,i}
\end{equation}
where $\mathcal{A}_{i,j}$ denotes the event $\boldsymbol\Delta_{i}=\boldsymbol\Delta_{i,j}$, with $\mathcal{A}_{i,0}$ being the correct-fix event, i.e., $\boldsymbol\Delta_{i}=\boldsymbol{0}$, and $N_{\mathrm{A},i}$ is the number of monitored incorrect-fix events. Here, $\PA{i}{j}$ denotes the probability of the event $\boldsymbol\Delta_{i}=\boldsymbol\Delta_{i,j}$ conditioned on $\mathcal{H}_i$, as given in \eqref{eq: prob_A_i_j}, and $\mathrm{P}_{\mathrm{A},\NM,i}$ denotes the total probability of unmonitored incorrect-fix events, i.e.,
\begin{equation}
    \mathrm{P}_{\mathrm{A},\NM,i} = 1 - \sum_{j=0}^{N_{\mathrm{A},i}} \mathrm{P}_{\mathrm{A},i,j}.
\end{equation}
The list of monitored incorrect-fix events $\mathcal{A}_{i,j}$, as shown in \eqref{eq: monitored_incorrect_fix}, 
is determined in Section \ref{sec3-cand}.

Substituting \eqref{eq-III-F-3} into \eqref{eq-III-F-2} yields an upper bound on the total integrity risk
\begin{equation}
 \mathrm{P}_{\mathrm{LOI}} \leq \sum_{i=0}^{N_\mathrm{H}} \PH{i}\sum_{j=0}^{N_{\mathrm{A},i}}\PA{i}{j}\mathrm{P}\left(\mathrm{HMI} |\mathcal{H}_i\cap\mathcal{A}_{i,j}\right)
    +\mathrm{P_{NM}}
\end{equation}
where $\mathrm{P_{NM}}$ denotes the total probability of unmonitored hypotheses and unmonitored incorrect-fix events, i.e.,
\begin{equation}
    \mathrm{P_{NM}} = \mathrm{P_{H,NM}} +  \sum_{i=0}^{N_\mathrm{H}} \PH{i}\mathrm{P}_{\mathrm{A,NM},i}.
\end{equation}
Therefore, the protection level for the $q$-th coordinate can be determined by solving
\begin{equation}
\label{eq-III-E-7}
\sum_{i=0}^{N_\mathrm{H}} \mathrm{IR}_{q,i} \left( \ell_q \right) = \mathrm{I}_{\mathrm{REQ},q} \left(1 - \frac{\mathrm{P}_{\NM}}{\IREQ}\right),
\end{equation}
where the integrity risk component $\mathrm{IR}_{q,i}(\ell_q)$ is defined as
\begin{equation}
    \mathrm{IR}_{q,i}(\ell_q) \triangleq \PH{i} \sum_{j=0}^{N_{\mathrm{A},i}}\PA{i}{j}\mathrm{P}\left( \mathrm{HMI}_q | \mathcal{H}_i\cap \mathcal{A}_{i,j}\right).
    \label{eq: ir_q_i_def}
\end{equation}
Here, $\mathrm{HMI}_q$ denotes the event
\begin{equation}
     \lvert \breve{x}_{q,0} - x_q \rvert > \ell_q \cap \boldsymbol{y} \in \mathbb{C}.
      \label{eq: HMI_q_def}
\end{equation}
The upper bounds on $\mathrm{IR}_{q,i}(\ell_q)$ are given below, and the proof is provided in the Appendix. Note that the subscript $q$ is dropped hereafter.

We start with a special case where \emph{the all-in-view and fault-tolerant solutions are all float}. In this case,
\begin{equation}
    \label{eq-III-E-2a}
\mathrm{IR}_0 \left( \ell \right) = 2\PH{0} Q\left( \frac{\ell}{\hat{\sigma}_{0}} \right)
\end{equation}
and for $1\leq i \leq N_{\mathrm{H}}$,
\begin{equation}
    \label{eq-III-E-2b}
\mathrm{IR}_i \left( \ell \right) = \PH{i} \left[ Q\left( \frac{\ell}{\hat{\sigma}_{0}} \right) + Q\left( \frac{\ell - T_i}{\hat{\sigma}_{i}} \right) \right]
\end{equation}
This is consistent with the baseline ARAIM equation \cite{blanch2015}.

We then consider the general case in which \emph{the all-in-view and the fault-tolerant solutions can either be float or fixed (including FAR and PAR)}.
Then, we have  
\begin{align}
\label{eq-III-E-3}
\mathrm{IR}_0 \left( \ell \right) \leq \PH{0} \sum_{j=0}^{N_{\mathrm{A},0}} \PA{0}{j} \Bigg[ & Q\left( \frac{\ell - \boldsymbol{\lambda}_0^{\top} \boldsymbol\Delta_{0,j}}{\breve{\sigma}_{0}} \right) \nonumber \\
& + Q\left( \frac{\ell + \boldsymbol{\lambda}_0^{\top} \boldsymbol\Delta_{0,j}}{\breve{\sigma}_{0}} \right) \Bigg]
\end{align}
and, for each monitored hypothesis $1\leq i \leq N_{\mathrm{H}}$,
\begin{align}
\label{eq-III-E-4}
\mathrm{IR}_i \left( \ell \right) &\leq  \PH{i} \, Q\left( \frac{\ell}{\breve{\sigma}_{0}} \right) \nonumber \\
& + \PH{i} \sum_{j=0}^{N_{\mathrm{A},i}}  \PA{i}{j} \Bigg[ Q\left( \frac{\ell - T_i - \boldsymbol{\lambda}_i^{\top} \boldsymbol\Delta_{i,j}}{\breve{\sigma}_{i}} \right) \nonumber \\
& \qquad + Q\left( \frac{\ell - T_i + \boldsymbol{\lambda}_i^{\top} \boldsymbol\Delta_{i,j}}{\breve{\sigma}_{i}} \right) \Bigg].
\end{align}
The two equations cover both fixed and float solutions: a float solution is a special case of PAR. For a float solution, we have $\PA{i}{0}=1$, $N_{\mathrm{A},i}=0$, and $\breve{\sigma}_i=\hat{\sigma}_i$.

\subsection{Determination of the Incorrect-Fix Events to be Monitored}\label{sec3-cand}

For each hypothesis $0 \leq i \leq N_{\mathrm{H}}$, the protection level in Section~\ref{sec3-pl} requires the list of monitored incorrect-fix events \eqref{eq: monitored_incorrect_fix}. Let $k_i$ denote the number of ambiguities that are to be fixed, i.e., those in $\boldsymbol{a}_i$. Let $\mathcal{A}_{i,j}$ denote the event $\boldsymbol\Delta_{i}=\boldsymbol\Delta_{i,j}$, where $\boldsymbol\Delta_{i}=\breve{\boldsymbol{a}}_i-\boldsymbol{a}_i$ is the ambiguity offset. For a hypothesis $\mathcal{H}_i$ with a fixed solution $\breve{x}_i$, we aim to choose a list of monitored incorrect-fix events 
\begin{equation}
\label{eq: monitored_incorrect_fix_1}
    \{\mathcal{A}_{i,j} ~|~ j=1, 2,\cdots,N_{\mathrm{A},i} \}   
\end{equation}
such that
\begin{equation}
\label{eq-III-F-1}
\mathrm{P}_{\mathrm{A},\NM,i} = 1 - \sum_{j=0}^{N_{\mathrm{A},i}} \PA{i}{j} \leq \mathrm{P}_{\mathrm{A},\mathrm{thr},i}
\end{equation}
where $\PA{i}{j}$ is the probability of $\mathcal{A}_{i,j}$ conditioned on $\mathcal{H}_i$, and $\mathrm{P}_{\mathrm{A},\mathrm{thr},i}$ denotes the threshold for the probability of unmonitored incorrect-fix events for $\mathcal{H}_i$. This threshold is nonnegative and chosen such that
\begin{equation}
\label{eq: P_A_thr_i}
\sum_{i=0}^{N_\mathrm{H}}\PH{i}\mathrm{P}_{\mathrm{A},\mathrm{thr},i} \leq \mathrm{P}_{\mathrm{A},\mathrm{thr}}
\end{equation}
where $\mathrm{P}_{\mathrm{A},\mathrm{thr}}$ is a predefined fraction of $\IREQ$, accounting for the total integrity risk from all unmonitored incorrect-fix events. Note that since the correct-fix event is always monitored, we always choose $\mathrm{P}_{\mathrm{A},\mathrm{thr},i}\leq1-\PA{i}{0}$. Please also note that if $\breve{x}_i$ is float (Remark 2), we have $k_i=0$, $\PA{i}{0}=1$, $N_{\mathrm{A},i}=0$, and $\mathrm{P}_{\mathrm{A},\mathrm{thr},i}=0$. In addition, \eqref{eq-fd-alpha} has a solution only if for every coordinate $q$,
\begin{equation}  \mathrm{P}_{\mathrm{FA},q,i}^{\mathrm{a}}\triangleq\frac{\mathrm{P}_{\mathrm{FA},q}^{\mathrm{a}}}{N_{\mathrm{H}}+1} -\frac{\mathrm{P}_{\mathrm{FA},q}}{\mathrm{P}_{\mathrm{FA}}}\mathrm{P}_{\mathrm{A},\NM,i} \geq 0.
\end{equation}
Therefore, the threshold is also chosen such that
\begin{equation}
\label{eq-III-G-FA}
\mathrm{P}_{\mathrm{A},\mathrm{thr},i} \leq \min_{q} \frac{\mathrm{P}_{\mathrm{FA},q}^{\mathrm{a}}}{N_{\mathrm{H}}+1}\frac{\mathrm{P}_{\mathrm{FA}}}{\mathrm{P}_{\mathrm{FA},q}},
\end{equation}
i.e., $\mathrm{P}_{\mathrm{A},\mathrm{thr},i}$ satisfies both the integrity requirement \eqref{eq: P_A_thr_i} and the continuity requirement \eqref{eq-III-G-FA}. If the condition in \eqref{eq-III-F-1} cannot be satisfied with this threshold, e.g., because the search below is stopped by a computational limit, the float solution is used for $\breve{x}_i$, for which $\boldsymbol{\Delta}_i\equiv\boldsymbol{0}$ and $\alpha_i=0$.

The list in \eqref{eq: monitored_incorrect_fix_1} is established in the decorrelated space. \emph{We drop the subscript $i$ here to lighten the notation}. First, the ambiguity $\boldsymbol{a}$ is transformed into $\boldsymbol{z} = \mathbf{Z}^{\top}\boldsymbol{a}$, and integer bootstrapping is performed on $\boldsymbol{z}$ as \cite{teunissen1998}, 
\begin{equation}
\breve{\boldsymbol{z}} = \lceil \hat{\boldsymbol{z}} + \left( \mathbf{L}^{-1} - \mathbf{I} \right) \left(\hat{\boldsymbol{z}}-\breve{\boldsymbol{z}} \right) \rfloor, ~~
\mathbf{Q}_{\hat{z}\hat{z}} = \mathbf{L} \mathbf{D} \mathbf{L}^{\top}
\end{equation}
where $\mathbf{L}^{-1}$ is lower triangular and 
\begin{equation}
    \mathbf{D} = \mathrm{diag}\left(\sigma_{1}^{2}, \cdots, \sigma_{s|S}^{2}, \cdots, \sigma_{k|K}^{2} \right).
\end{equation}
Let $\boldsymbol\Delta^{\prime} = \breve{\boldsymbol{z}} - \boldsymbol{z}$ be the offset of decorrelated ambiguities; then, $\boldsymbol\Delta = \breve{\boldsymbol{a}} - \boldsymbol{a} =\mathbf{Z}^{-\top}\boldsymbol\Delta^{\prime}$.
The probability mass of the ambiguity offset, under the associated hypothesis $\mathcal{H}_i$, is
\begin{equation}
\mathrm{P}\left(\boldsymbol\Delta^{\prime}| \mathcal{H}_i\right) = \prod_{s=1}^{k} p_s,
\end{equation}
with the probability component
\begin{equation}
\label{eq: IB-PMF-A}
p_s = \Phi\!\left( \frac{1-2w_s}{2\sigma_{s|S}} \right) + \Phi\!\left( \frac{1+2w_s}{2\sigma_{s|S}} \right) - 1.
\end{equation}
Here, $w_s = \boldsymbol{l}_s^{\top}\boldsymbol\Delta^{\prime}$ relies only on the first $s$ entries of $\boldsymbol\Delta^{\prime}$, because $\boldsymbol{l}_s$ denotes the $s$-th column of the upper triangular matrix $\mathbf{L}^{-\top}$. Let
\begin{equation}
\label{eq: IB-PMF-B}
    \boldsymbol\Delta^{\prime}=[\Delta^{\prime}_{1} ~ \cdots ~\Delta^{\prime}_{s} ~\cdots ~\Delta^{\prime}_{k}]^{\top}.
\end{equation}
The factor $p_s$ is the probability that the $s$-th
ambiguity $z_s$ is fixed with an offset $\Delta^{\prime}_{s}$, conditioned on the offsets of the previously fixed ambiguities. Because $p_s$ decreases as $|w_s|$ increases, we find a rule to sort $\Delta^{\prime}_{s}$ in the descending order of $p_s$: $p_s$ is higher when 
$\Delta^{\prime}_{s}$ is closer to the conditional center $c_s=\Delta^{\prime}_{s} - w_s$.

\begin{figure}[!t]
\centering
\includegraphics[width=\columnwidth]{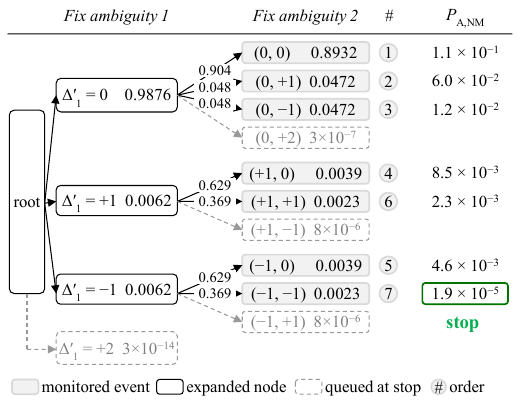}
\caption{Determination of the incorrect-fix events that need to be monitored using a search tree, illustrated with two ambiguities.}
\label{fig_bestfirst}
\end{figure}

Based on \eqref{eq: IB-PMF-A} and \eqref{eq: IB-PMF-B}, we develop an approach to efficiently find a list of monitored incorrect-fix events \eqref{eq: monitored_incorrect_fix_1}  such that \eqref{eq-III-F-1} is satisfied. This method uses a search tree, as illustrated in \textbf{Fig.~\ref{fig_bestfirst}}. The $s$-th level of the tree denotes fixing the $s$-th ambiguity, a node at that level denotes the partial offset $(\Delta^{\prime}_1, \cdots, \Delta^{\prime}_s)$, and the probability of a node equals the product of the probabilities along its path, i.e., $p_1p_2\cdots p_s$. Since every factor $p_s$ is at most one, the probability of a node is an upper bound on the probability of any \emph{complete offset} $(\Delta^{\prime}_1, \cdots, \Delta^{\prime}_k)$ below it. Using this property, the list of monitored ambiguity offsets can be determined using a  best-first search as follows.

Initialized with the root (no ambiguity is fixed), a list of candidate nodes is maintained. At each step, the node with the largest probability is removed from the list. If it is a complete offset, it is added to the list of monitored events; otherwise, it is expanded by considering one more ambiguity. For the latter case, for example, if this node denotes the partial offset $(\Delta^{\prime}_1, \cdots, \Delta^{\prime}_s)$, it is expanded by considering the possible values of $\Delta^{\prime}_{s+1}$, in the order of increasing distance to the conditional center $c_{s+1}$, i.e., in the descending order of $p_{s+1}$. This process forms multiple new nodes at the ($s+1$)-th level. The search terminates once \eqref{eq-III-F-1} is satisfied.

\textbf{Fig.~\ref{fig_bestfirst}} illustrates the search for two ambiguities with $\sigma_{1}=0.20$, $\sigma_{2|1}=0.30$, and $[\mathbf{L}^{-1}]_{2,1}=-0.4$. At the first level, the probability of the node $\Delta^{\prime}_1=0$ is 0.9876, and those of $\Delta^{\prime}_1=+1$ and $\Delta^{\prime}_1=-1$ are both 0.0062. So, the first node has the largest probability and thus is expanded by considering the second ambiguity. The 2nd level node ($\Delta^{\prime}_1,\Delta^{\prime}_2$)=(0,0), corresponding to the correct-fix event, has the largest probability 0.8932. Since this is a complete offset, it is then added to the list of monitored events. The 2nd level nodes ($\Delta^{\prime}_1,\Delta^{\prime}_2$)=(0,+1) and (0,-1) both have the largest probability 0.0472, and they are added to the list. Next, the 1st level nodes $\Delta^{\prime}_1=1$ and $\Delta^{\prime}_1=-1$ both have the largest probability 0.0062; they are now respectively expanded by considering $\Delta^{\prime}_2$. The search stops after seven events are added to the list: in this case, the probability of unmonitored events is $1.9\times10^{-5}$, which is smaller than the threshold $\mathrm{P}_{\mathrm{A},\mathrm{thr},i} = 10^{-3}$ (for illustration only).

\subsection{Partial Ambiguity Resolution}\label{sec3-par}

Fixing an ambiguity vector with a low success rate is undesirable: the fixed solution would suffer from frequent incorrect fixes, and a large number of  incorrect-fix events would need to be monitored (Section~\ref{sec3-cand}). Leaving all the ambiguities float, on the other hand, wastes the benefit from the integer nature of ambiguities. Partial ambiguity resolution (PAR) addresses this by fixing only a subset of the ambiguities that can be fixed reliably. As mentioned in Section~\ref{sec3-fix}, PAR determines which ambiguities are included in $\boldsymbol{a}_i$, and the remaining ones are kept in $\boldsymbol{b}_i$ as real-valued parameters (Remark~1).

For each solution $0 \leq i \leq N_{\mathrm{H}}$, a candidate set of ambiguities is accepted for fixing only if its IB success rate, evaluated with \eqref{eq-II-D-6} after decorrelation \eqref{eq-II-D-1}, satisfies
\begin{equation}
\label{eq-III-D-0}
\PA{i}{0} = \prod_{s=1}^{k_i}\left[2\Phi \left( \frac{1}{2\sigma_{s|S}} \right)-1 \right] \geq \mathrm{P}_{\mathrm{S,thr},i}
\end{equation}
where $\mathrm{P}_{\mathrm{S,thr},i}$ is a predefined success-rate threshold and $k_i$ is the number of ambiguities in the candidate set. Since the list of monitored incorrect-fix events must cover a total probability of $1-\PA{i}{0}-\mathrm{P}_{\mathrm{A},\mathrm{thr},i}$, this threshold affects the number of monitored incorrect-fix events: the closer $\mathrm{P}_{\mathrm{S,thr},i}$ is to $1-\mathrm{P}_{\mathrm{A},\mathrm{thr},i}$, the shorter the list will be.

The candidate sets can be generated in different ways. The only requirement of the proposed method is that the selection depends only on the covariance matrix of the float solution. Two selection methods are considered here: 1) satellite elimination and 2) selection in the decorrelated space. Both of them will stop removing more ambiguities when the first candidate set satisfying \eqref{eq-III-D-0} is found. If no 
such set exists, no ambiguity will be fixed.

\medskip
\noindent 1) \textit{Satellite Elimination}
\medskip

The ambiguities are selected per satellite. First, the candidate set initially contains the ambiguities of all the satellites. If the success rate condition \eqref{eq-III-D-0} is not satisfied, the satellite whose ambiguities have the largest variance is removed from the set, and then the success rate of the remaining ambiguities is evaluated again;  this is repeated until \eqref{eq-III-D-0} is satisfied or the number of remaining satellites falls below a predefined minimum. The ambiguities of the different frequencies of a satellite are removed together. Each candidate set is decorrelated and fixed by IB, as described in Section~\ref{sec: 2-D}, i.e., the vector $\boldsymbol{a}_i$ consists of the ambiguities of the selected satellites.

This method is simple, and the fixed ambiguities keep their physical meaning, e.g., ambiguities of newly tracked or low-elevation satellites are excluded first. However, it is not effective when the ambiguities of all satellites are poorly determined, for example, at the beginning of the convergence period. In this case, often no ambiguity can be fixed by using this method.

\medskip
\noindent 2) \textit{Selection in the Decorrelated Space}
\medskip

The ambiguities are selected in the decorrelated space \cite{teunissen1999par}. First, LAMBDA decorrelation \eqref{eq-II-D-1} is applied to all the observable ambiguities of the $i$-th solution, i.e., $\hat{\boldsymbol{z}}_i=\mathbf{Z}_i^{\top}\hat{\boldsymbol{a}}_i$, which also gives the factorization $\mathbf{Q}_{\hat{z}\hat{z},i}=\mathbf{L}\mathbf{D}\mathbf{L}^{\top}$ in \eqref{eq-II-D-2} (the subscript $i$ is omitted for $\mathbf{L}$ and $\mathbf{D}$).
Only the first $k_i$ decorrelated ambiguities
are fixed:
\begin{equation}
\label{eq-III-H-1}
\boldsymbol{z}_{i,\mathrm{S}} = \mathbf{Z}_{i,\mathrm{S}}^{\top}\boldsymbol{a}_i,
\end{equation}
where $\mathbf{Z}_{i,\mathrm{S}}$ contains the first $k_i$ columns of $\mathbf{Z}_i$. Since $\mathbf{L}$ is lower triangular, the covariance matrix of $\hat{\boldsymbol{z}}_{i,\mathrm{S}}$ is given as
$\mathbf{L}_{\mathrm{S}}\mathbf{D}_{\mathrm{S}}\mathbf{L}_{\mathrm{S}}^{\top}$, where $\mathbf{L}_{\mathrm{S}}$ and $\mathbf{D}_{\mathrm{S}}$ are the leading $k_i\times k_i$ blocks of $\mathbf{L}$ and $\mathbf{D}$. Hence, fixing $\boldsymbol{z}_{i,\mathrm{S}}$ with IB is identical to the first $k_i$ steps of IB applied to the full vector, and its success rate is the product of the first $k_i$ factors in \eqref{eq-II-D-6},
\begin{equation}
\prod_{s=1}^{k_i}\left[2\Phi \left( \frac{1}{2\sigma_{s|S}} \right)-1 \right].
\end{equation}
Therefore, no search over candidate sets is needed: $k_i$ is directly chosen as the largest number that satisfies \eqref{eq-III-D-0}. Then, $\boldsymbol{z}_{i,\mathrm{S}}$ serves as the vector $\boldsymbol{a}_i$ in Section~\ref{sec3-fix}, and the other decorrelated ambiguities are kept in $\boldsymbol{b}_i$ as real-valued parameters (see Remark~1: $\boldsymbol{a}_i$ is not necessarily the original ambiguities).

Note that this method exploits integer combinations of the ambiguities, such as wide-lane-like combinations, which can often be fixed reliably much earlier than the original ambiguities. It therefore tends to fix ambiguities earlier during the convergence period. On the other hand, these integer combinations have no direct physical meaning, and they change over time as $\mathbf{Z}_i$ is recomputed.

\medskip

These two methods select the ambiguities based only on the covariance matrix and can be used in the proposed integrity monitoring method without modification. They are compared in Section~\ref{sec4}. In either method, PAR is applied to the all-in-view solution and each fault-tolerant solution ($1\leq i \leq N_{\mathrm{H}}$) independently. If the all-in-view solution is float, the fault-tolerant solutions should also be float. This is because fixing the fault-tolerant solutions in this case would bring little impact on the protection levels while significantly increasing the computational load.

\section{Illustrative Examples}\label{sec4}

In this section, the proposed approach is demonstrated using a simplified PPP-RTK model. The algorithm itself also applies to PPP and RTK. We first describe the PPP-RTK model, together with the parameter settings. Then, the results are presented and discussed.   

\subsection{PPP-RTK Model and Simulation Setup}

\noindent 1) \textit{Measurement Models}
\medskip

We start from the measurement model for PPP-RTK. Undifferenced and uncombined dual-frequency GPS and BDS-3 code and carrier-phase observations are used. Each observation is modeled as a function of the receiver and satellite positions, the receiver and satellite clock offsets, the receiver inter-system bias, the zenith wet tropospheric delay, the slant ionospheric delay, the receiver and satellite signal biases, and the measurement noise; for the carrier phases, they additionally contain the integer ambiguities. Model-based corrections such as phase wind-up and dry tropospheric delays are applied. The observations are used with real-time correction products, including those for the satellite orbits, clocks, and code and phase biases. These corrections are applied directly to the code- and carrier-phase observations before they are fed into the estimator. The residual errors of these corrections are included in the measurement noise together with the receiver noise. In contrast, tropospheric and ionospheric corrections are not directly applied to the raw observations; instead, they are fed into the estimator as pseudo-observations. 

\medskip
\noindent 2) \textit{Estimators and Error Models}
\medskip

Both the all-in-view and fault-tolerant float solutions are obtained using a sequential estimator; for example, a Kalman filter (KF), or a sliding-window least-squares estimator. The measurement vector consists of corrected code and carrier-phase observations and atmospheric corrections. The state vector includes the receiver position coordinates, the receiver clock offset, the inter-system bias, the zenith wet tropospheric delay, the slant ionospheric delays, and the cycle ambiguities. Let $\boldsymbol{u}$ denote the vector of the \textit{undifferenced} ambiguities here. Its entries are real-valued rather than integers, since each of them is the sum of an integer ambiguity and a receiver phase bias that is common to all the satellites of the same constellation and frequency.  

As a result, to compute the fixed solutions, one more step is introduced before ambiguity resolution. For each all-in-view or fault-tolerant solution, a reference satellite is first selected for each constellation and frequency; the between-satellite single-differenced ambiguities are then
\begin{equation}
\label{eq: single_difference-eq}
\hat{\boldsymbol{a}}_i = \boldsymbol{\Gamma}_i \hat{\boldsymbol{u}}_i, \qquad \mathbf{Q}_{\hat{a}\hat{a},i} = \boldsymbol{\Gamma}_i \mathbf{Q}_{\hat{u}\hat{u},i} \boldsymbol{\Gamma}_i^{\top}
\end{equation}
where $i$ is the index of the hypothesis, $\boldsymbol{a}$ is the vector of differenced ambiguities, and $\boldsymbol{\Gamma}_i$ is the single-differencing matrix. Let $s$ denote a non-reference satellite, and let $p$ represent the reference satellite of the same constellation and frequency. Then, the single-differenced ambiguity of satellite $s$ is given as 
\begin{equation}
    {a}_{i,s} = {u}_{i,s} - {u}_{i,p},
\end{equation}
where ${u}_{i,s}$ and ${u}_{i,p}$ denote the undifferenced ambiguities of satellites $s$ and $p$, respectively.  In this way, the receiver phase biases cancel out, and ${\boldsymbol{a}}_i$ is an integer vector. Then, the PAR in Section~\ref{sec3-par} is applied to $\hat{\boldsymbol{a}}_i$. With the two PAR methods, the ambiguities that are fixed are integer combinations of the undifferenced ambiguities, $\mathbf{T}_i\boldsymbol{u}_i$. The matrix $\mathbf{T}_i$ is different for the two PAR methods. For the 1) satellite elimination method, $\mathbf{T}_i=\boldsymbol{\Gamma}_{i,\mathrm{S}}$, i.e., the single-differencing matrix formed with the selected satellites only, and the reference satellites are chosen among them. With 2) selection in the decorrelated space, combining the two transformations in \eqref{eq-III-H-1} and \eqref{eq: single_difference-eq} gives
\begin{equation}
\boldsymbol{z}_{i,\mathrm{S}} = \mathbf{Z}_{i,\mathrm{S}}^{\top}\boldsymbol{\Gamma}_i\boldsymbol{u}_i = \mathbf{T}_i\boldsymbol{u}_i, \qquad \mathbf{T}_i = \mathbf{Z}_{i,\mathrm{S}}^{\top}\boldsymbol{\Gamma}_i .
\end{equation}
The fixed solution \eqref{eq: fixed_b} is then computed with 
$\hat{\boldsymbol{a}}_i=\mathbf{T}_i\hat{\boldsymbol{u}}_i$, $\mathbf{Q}_{\hat{a}\hat{a},i}=\mathbf{T}_i\mathbf{Q}_{\hat{u}\hat{u},i}\mathbf{T}_i^{\top}$, and $\mathbf{Q}_{\hat{b}\hat{a},i}=\mathbf{Q}_{\hat{b}\hat{u},i}\mathbf{T}_i^{\top}$. This follows the statement in Remark 1: $\boldsymbol{a}_i$ can be a transformation or selection of the original ambiguities. 

Note that for both methods, the reference satellites are chosen independently for each hypothesis, based only on the covariance of the float solution. The implementation details of PPP-RTK can be found in the literature \cite{zhang2023singleepoch,li2022ppprtk,teunissen2015ppprtk}, which are not the focus of this work.

The error models of the observations and corrections, the state initialization, and the process noises are listed in Tables~\ref{tab:errmodel}--\ref{tab:init}. The values are preliminary and are used for demonstration purposes only. The model further assumes that (a) all the error models are accurately known, (b) all the errors follow zero-mean Gaussian distributions, and (c) there is no spatial or temporal correlation between the errors. The proposed algorithm also applies to correlated Gaussian errors. The extension to correlated non-Gaussian errors can be achieved using the overbounding techniques \cite{gallon2022,blanch2025gaussian,wang2026gmm} and will be discussed in our future work.

\begin{table}[!t]
\caption{Stochastic Models of the Observations and the Corrections}
\label{tab:errmodel}
\centering
\footnotesize
\setlength{\tabcolsep}{3pt}
\begin{threeparttable}
\begin{tabular}{|l|l|}
\hline
Error source & Standard deviation (std.) \\
\hline
Carrier phases & {$\sqrt{c_{\phi}^2 + c_{\phi}^2/\sin^2\theta}$, $c_{\phi} = 0.005$ m} \\
Pseudoranges & {$\sqrt{c_{\rho}^2 + c_{\rho}^2/\sin^2\theta}$, $c_{\rho} = 0.5$ m} \\
Orbit and clock corrections & 0.05 m (line-of-sight range) \\
Satellite code bias corrections & 0.02 m \\
Satellite phase bias corrections & 0.02 cycle \\
Tropospheric corrections & 0.10 m (zenith wet delay) \\
Ionospheric corrections & 0.05 m (slant delay) \\
\hline
\end{tabular}
\begin{tablenotes}
\item Note: $\theta$ is the satellite elevation angle.
\end{tablenotes}
\end{threeparttable}
\end{table}

\begin{table}[!t]
\caption{State Initialization and Process Noise}
\label{tab:init}
\centering
\footnotesize
\setlength{\tabcolsep}{3pt}
\begin{threeparttable}
\begin{tabular}{|l|l|l|l|}
\hline
State & Init. value & Init. std.\tnote{a} & Proc. noise\tnote{b} \\
\hline
Receiver position & truth + noise & 50/50/100 m & 100 \\
Receiver clock offset &  truth + noise & 100 m & 100 \\
Inter-system bias & 0 & 10 m & $10^{-3}$ \\
Zenith wet delay & 0 &  1 m & $10^{-4}$ \\
Slant ionospheric delays & 0 & 10 m & $0.05$ \\
Undifferenced ambiguities & 0 & $10^3$ cycles & constant \\
\hline
\end{tabular}
\begin{tablenotes}
\item[a] For the receiver position: east/north/up.
\item[b] Random walk, in m/$\sqrt{\mathrm{s}}$.
\end{tablenotes}
\end{threeparttable}
\end{table}

\medskip
\noindent 3) \textit{Simulation Scenario}
\medskip

We consider an advanced air mobility (AAM) vehicle that operates in an open-sky condition. The vehicle travels northward at a constant speed of 20.0~m/s, with a starting point at (30.53$^\circ$N, 114.36$^\circ$E, 100~m). The flight lasts 300 seconds with a sampling interval of 1 second. GPS and BDS-3 satellite positions are derived from precise orbit files, and the raw observations and correction products are simulated with the models described above. The prior fault probabilities, integrity performance requirements, and algorithm settings are listed in Table~\ref{tab:const}.

\begin{table}[!t]
\caption{Integrity Monitoring Parameters}
\label{tab:const}
\centering
\footnotesize
\setlength{\tabcolsep}{3pt}
\begin{threeparttable}
\begin{tabular}{|>{\raggedright\arraybackslash}p{2.5in}|>{\raggedright\arraybackslash}p{0.6in}|}
\hline
Parameter & Value \\
\hline
Probability of satellite fault \tnote{*} & $10^{-5}$ \\
Probability of tropospheric correction fault & $10^{-9}$ \\
Total integrity risk $\mathrm{I}_{\mathrm{REQ}}$ & $10^{-7}$ \\
Integrity risk allocation (E, N) & $10^{-9}$ \\
Integrity risk allocation (U) & $9.8\times10^{-8}$ \\
False alert budget (E, N) & $4.5\times10^{-8}$ \\
False alert budget (U) & $3.9\times10^{-6}$ \\
Budget for unmonitored faults $\mathrm{P_{H,thr}}$ & $6\times10^{-8}$ \\
Budget for unmonitored incorrect-fix events $\mathrm{P}_{\mathrm{A,thr}}$ & {$10^{-8}$} \\
Success rate threshold for all-in-view solution & $0.9999$ \\
Success rate threshold for fault-tolerant solution & $0.99$ \\
{Fraction of $\mathrm{P}_{\mathrm{FA},q}$ for incorrect fixes, $\mathrm{P}^{\mathrm{a}}_{\mathrm{FA},q}/\mathrm{P}_{\mathrm{FA},q}$} & {$0.5$} \\

\hline
\end{tabular}
\begin{tablenotes}
\item[*] This fault probability accounts for all fault sources that affect an individual satellite, including faults in satellite orbits, clocks, signal biases, and ionospheric corrections.
\end{tablenotes}
\end{threeparttable}
\end{table}

\subsection{Results and Analysis}

\begin{figure}[!t]
\centering
\includegraphics[width=0.92\columnwidth]{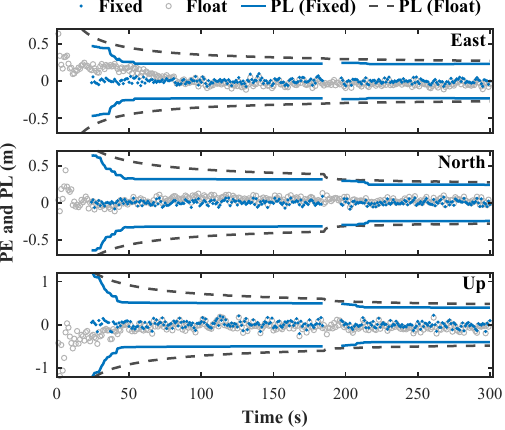}
\caption{Position errors (PE) and protection levels (PL) of the float and full AR solutions in the fault-free condition (KF).}
\label{fig_pl_cmp}
\end{figure}

Fig.~\ref{fig_pl_cmp} compares the position errors and protection levels of the float and full AR (FAR) solutions obtained with the KF in the fault-free condition. For the first 23~s, the success rate of the all-in-view solution is below the threshold, and thus no ambiguity is fixed and only the float solution is available. Once the ambiguities are fixed, both the position errors and the protection levels are reduced substantially. For example, at 50~s, the vertical PL (VPL) is reduced from 0.92~m to 0.52~m. As the float solution converges, the difference decreases. In addition, at 185 s, a new satellite is tracked. Its newly initialized ambiguities reduce the success rate of the all-in-view solution below the threshold, and thus FAR falls back to the float solution until 196 s. After the ambiguities of the new satellite are fixed, the PLs decrease further. 

\begin{figure}[!t]
\centering
\includegraphics[width=0.92\columnwidth]{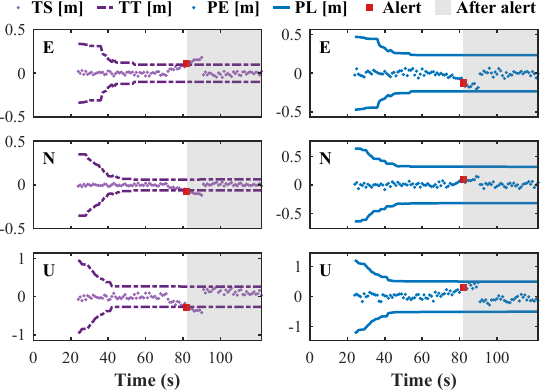}
\caption{Fault detection results with a ramp fault in the orbit and clock corrections of G05 from 70 to 90 s (KF, full AR). Left: test statistics (TS) and thresholds (TT) of the subset excluding G05; right: position errors (PE) and protection levels (PL) of the all-in-view solution. Only the epochs with fixed ambiguities are shown. The red squares mark the first alert, and the gray areas the epochs after it.}
\label{fig_det_sis}
\end{figure}

\begin{figure}[!t]
\centering
\includegraphics[width=0.92\columnwidth]{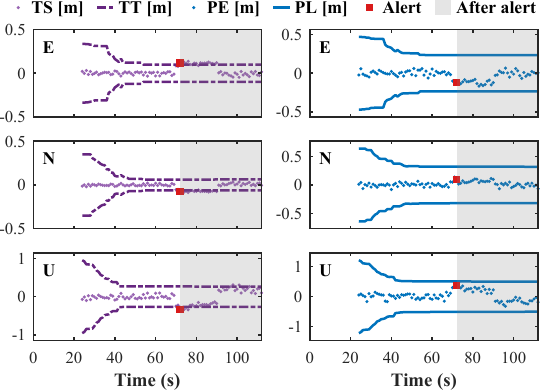}
\caption{Undetected 2-cycle slip on the first-frequency carrier phase of G05 from 70 s (KF, full AR). The panels and markers are as in Fig.~\ref{fig_det_sis}.}
\label{fig_det_slip}
\end{figure}

To validate the fault detection performance, two faults are separately injected into satellite G05 from 70 to 90 s: a ramp fault of 0.05 m/s in the orbit and clock corrections, and an undetected cycle slip of 2 cycles on the L1 carrier phase. FAR is used in both cases. Figs.~\ref{fig_det_sis} and~\ref{fig_det_slip} show the solution separation tests that exclude G05 (left), and also the position errors and protection levels of the all-in-view solution (right). The curves after the first alert are shaded, since the system stops providing solutions once a fault is detected. The results suggest that for both faults, the fault detector can detect the faults effectively, and the position errors remain within the PLs until the alert is raised.

\begin{figure}[!t]
\centering
\includegraphics[width=0.92\columnwidth]{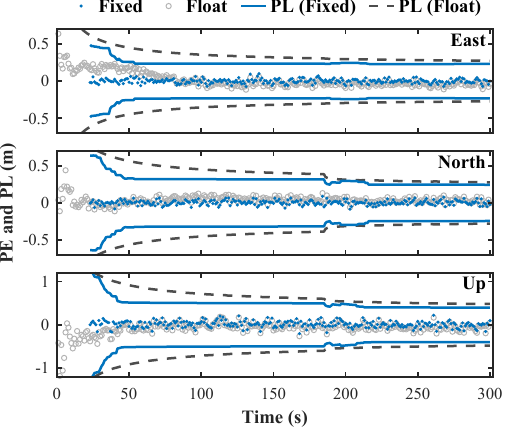}
\caption{Position errors (PE) and protection levels (PL) with PAR by satellite elimination in the fault-free condition (KF).}
\label{fig_par1}
\end{figure}

\begin{figure}[!t]
\centering
\includegraphics[width=0.92\columnwidth]{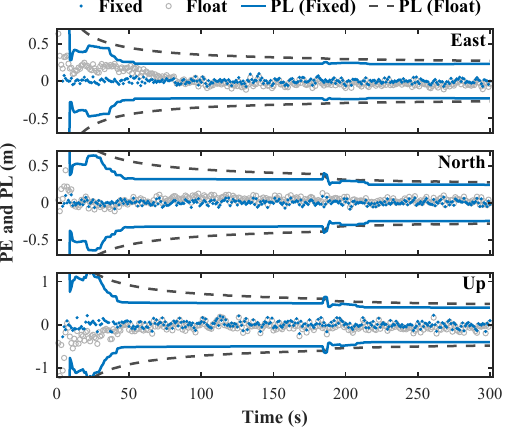}
\caption{Position errors (PE) and protection levels (PL) with PAR in the decorrelated space in the fault-free condition (KF).}
\label{fig_par2}
\end{figure}

\begin{figure}[!t]
\centering
\includegraphics[width=0.92\columnwidth]{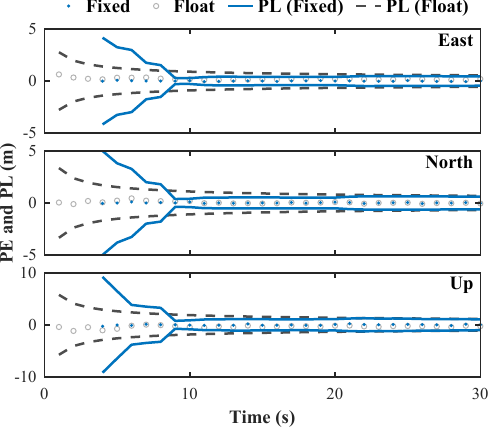}
\caption{First 30 s of Fig.~\ref{fig_par2}: position errors (PE) and protection levels (PL) with PAR in the decorrelated space (KF).}
\label{fig_par2_zoom}
\end{figure}

\begin{figure}[!t]
\centering
\includegraphics[width=0.92\columnwidth]{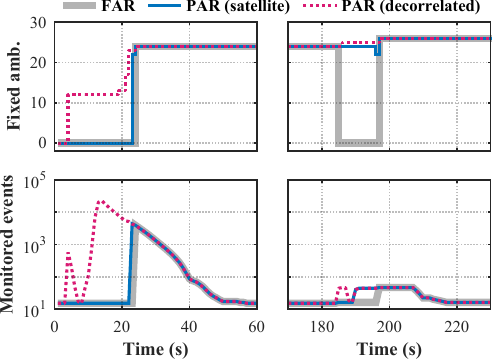}
\caption{Number of fixed ambiguities of the all-in-view solution (top) and total number of monitored fixing events (bottom) with full AR and two PAR methods, during the initial convergence (left) and when a new satellite is tracked (right). Note that the three AR strategies coincide outside the periods shown.}
\label{fig_nfix}
\end{figure}

Next, the two partial AR (PAR) methods are compared in the fault-free condition. Figs.~\ref{fig_par1} and~\ref{fig_par2} show the results with PAR by satellite elimination and by selection in the decorrelated space, respectively. Fig.~\ref{fig_par2_zoom} zooms out the first 30 s of Fig.~\ref{fig_par2} to offer a clearer view. In addition, Fig.~\ref{fig_nfix} compares the numbers of fixed ambiguities of the all-in-view solution and the numbers of monitored fixing events of the three AR strategies. For the two PAR methods, the minimum number of fixed ambiguities is both set to 12, which is around 50\% of total number of ambiguities of the all-in-view solution.

With \emph{satellite elimination}, the ambiguities are firstly fixed at 23 s; this is only 1 s earlier than FAR. This is because at the beginning of the filter, all the ambiguities are poorly determined; so the AR success rate can hardly be increased by leaving the ambiguities of some satellites as float. In contrast, the benefit of this method appears when a new satellite gets tracked at 185 s: excluding its ambiguities increases the success rate above the threshold; so the fixed solution is available and offers lower PLs than the float solution.

For PAR with \emph{selection in the decorrelated space}, the fixed solution becomes available at 4 s, much earlier than FAR. At 4 s, it fixes 12 decorrelated ambiguities for the all-in-view solution (Fig.~\ref{fig_nfix}), and this number increases as the filter converges. However, as shown in Fig.~\ref{fig_par2_zoom}, from 4 to 8 s, the PLs of the fixed solution are larger than those of the float solution. This results from the combined effect of ambiguity resolution on the test thresholds, the solution variances, and the probabilities of the incorrect-fix events.  In addition, as shown in Fig.~\ref{fig_nfix}, the number of monitored fixing events varies non-monotonically over time: it rises sharply whenever additional ambiguities are fixed for the all-in-view or fault-tolerant solutions, and it decreases as the filter converges.

\begin{figure}[!t]
\centering
\includegraphics[width=0.92\columnwidth]{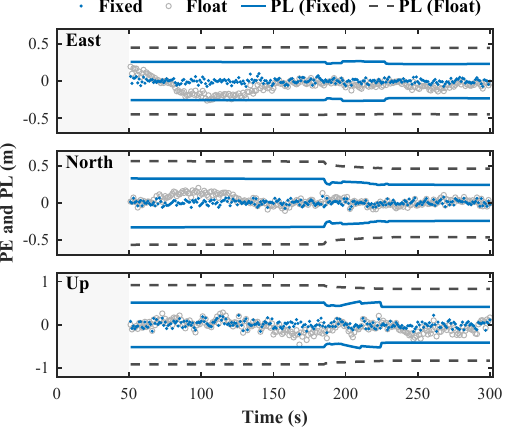}

\caption{Position errors and protection levels of the SWLS estimator with a 50-epoch window and PAR by satellite elimination in the fault-free condition. The shaded area is the window-filling period.}
\label{fig_swls}
\end{figure}

Finally, Fig.~\ref{fig_swls} shows the results of a sliding-window least-squares (SWLS) estimator with a window length of 50 epochs in the fault-free condition. PAR is achieved by satellite elimination. The other PAR method gives similar results, which are not shown. The first 50 s, during which the window is being filled, are shaded. In contrast to the KF, the SWLS estimator uses only the information within the window; so its PLs do not keep decreasing. Therefore, ambiguity resolution brings a larger benefit than with the KF. The finite window also limits the time during which a past fault affects the solutions. Note that the effect of the exposure time on the prior fault probabilities is not a focus of this work and left for future research.

\section{Conclusion}\label{sec5}

In this article, we developed an integrity monitoring algorithm for GNSS carrier-phase positioning enabled by ambiguity resolution. It accounts for measurement faults and incorrect ambiguity fixes simultaneously with a dual-layer multiple hypothesis solution separation (DL-MHSS) scheme. The proposed DL-MHSS scheme monitors the measurement faults in the first layer and the incorrect-fix events in the second layer. Fault detection is achieved by comparing the all-in-view solution with the fault-tolerant solutions. And the protection levels are rigorously derived while accounting for possible incorrect-fix events. Partial ambiguity resolution (PAR) is also considered to improve integrity performance. Simulation results with a PPP-RTK model show the effectiveness of the  proposed method  and highlight the benefit of ambiguity resolution on improving both navigation accuracy and integrity. This work is beneficial to achieving accurate and high-integrity GNSS navigation. Our future work will (a) consider other ambiguity resolution methods, (b) include fault exclusion, and (c) accommodate time-correlated noise.

\section*{Acknowledgment}
 The authors thank Dr. Yawei Zhai and Dr. Zhen Gao of Shanghai Jiao Tong University for their contributions to the conference paper \cite{wang2023itm} on which this work is based. ChatGPT (OpenAI) and Claude (Anthropic) were used during manuscript preparation to help polish the language and improve the visual presentation of the figures. All the content was reviewed and edited by the authors.

\appendix
\makeatletter\renewcommand{\p@subsection}{}\makeatother


Appendix~\ref{appendix-A} gives Lemma 1 and formulates estimation error decompositions. Then, Appendices~\ref{appendix-B}--\ref{appendix-D} prove the integrity risk bounds in \eqref{eq-III-E-2a}--\eqref{eq-III-E-4}. Appendix \ref{appendix-E} derives an efficient expression for the solution separation variance \eqref{eq-fd-4}, and Appendix \ref{appendix-F} bounds the false alert probability. Throughout, $Q(\cdot)$ is the standard normal tail probability, and the subscript $q$ is dropped  except in Appendix \ref{appendix-F}.

\subsection{Lemma 1 and Error Decompositions}
\label{appendix-A}
 
The proofs in Section \ref{sec3-fix} and in other Appendices all rely on the following property of the fixed solutions, which holds for both FAR and PAR. Please note that as mentioned earlier, the vector $\boldsymbol{a}_i$ only includes the subset of ambiguities that are to be fixed (Remark 1).

\medskip
\noindent \textbf{Lemma 1}. For $0 \leq i \leq N_{\mathrm{H}}$, let $\boldsymbol{a}_i$ include the ambiguities to be fixed and $\boldsymbol{b}_i$ include the remaining unknowns, as in Section~\ref{sec3-fix}, in which the ambiguity transformation (Remark~1) and this partition depend only on the covariance matrix of the float solution. Then, under every hypothesis, the noise component of the fixed solution
\begin{equation}
\label{eq-A-0}
\breve{\boldsymbol{\epsilon}}_{b,i} = \left(\mathbf{S}_{b,i} - \mathbf{Q}_{\hat{b}\hat{a},i}\mathbf{Q}_{\hat{a}\hat{a},i}^{-1}\mathbf{S}_{a,i}\right) \boldsymbol{\varepsilon}
\end{equation}
is distributed as $\mathcal{N}(\mathbf{0}, \mathbf{Q}_{\breve{b}\breve{b},i})$ and independent of the float ambiguities $\hat{\boldsymbol{a}}_i$. Consequently, $\breve{\boldsymbol{\epsilon}}_{b,i}$ is independent of the fixed ambiguities $\breve{\boldsymbol{a}}_i$ and of the ambiguity offset $\boldsymbol\Delta_i$.

\medskip
\noindent\textbf{Proof}. Under every hypothesis, $\hat{\boldsymbol{a}}_i = \mathbf{S}_{a,i}\boldsymbol{y}$ is the sum of the noise $\mathbf{S}_{a,i}\boldsymbol{\varepsilon}$ and a term that does not depend on $\boldsymbol{\varepsilon}$. The latter term includes the truth ${\boldsymbol{a}}_i$ and possibly, the effect of a fault. By covariance propagation,  we have
\begin{equation} \mathbf{Q}_{\hat{a}\hat{a},i}=\mathbf{S}_{a,i}\mathbf{Q}_{yy}\mathbf{S}_{a,i}^{\top}, \quad \mathbf{Q}_{\hat{b}\hat{a},i}=\mathbf{S}_{b,i}\mathbf{Q}_{yy}\mathbf{S}_{a,i}^{\top},
\end{equation}
and thus,
\begin{align}
\mathrm{cov}\left(\breve{\boldsymbol{\epsilon}}_{b,i}, ~\mathbf{S}_{a,i}\boldsymbol{\varepsilon}\right) &= \left(\mathbf{S}_{b,i} - \mathbf{Q}_{\hat{b}\hat{a},i}\mathbf{Q}_{\hat{a}\hat{a},i}^{-1}\mathbf{S}_{a,i}\right)\mathbf{Q}_{yy}\mathbf{S}_{a,i}^{\top} \nonumber\\&= \mathbf{0}.
\end{align}
Both terms are jointly Gaussian, so $\breve{\boldsymbol{\epsilon}}_{b,i}$ is independent of $\hat{\boldsymbol{a}}_i$. Also, since $\breve{\boldsymbol{a}}_i$ and $\boldsymbol\Delta_i$ are functions of $\hat{\boldsymbol{a}}_i$ only, and are therefore also independent of $\breve{\boldsymbol{\epsilon}}_{b,i}$. \ $\blacksquare$

Under a hypothesis $\mathcal{H}_i$ with $1 \leq i \leq N_{\mathrm{H}}$, the error of the all-in-view solution can be decomposed as
\begin{equation}
\label{eq-A-1}
\breve{x}_0 - x = \breve{\epsilon}_0 + \zeta_i, \qquad
\zeta_i \triangleq \boldsymbol{\lambda}_0^{\top} \boldsymbol\Delta_0 + \breve{\boldsymbol{s}}_{0}^{\top} \mathbf{F}_i \boldsymbol{\delta}_i
\end{equation}
where $\boldsymbol\Delta_0=\breve{\boldsymbol{a}}_0-\boldsymbol{a}_0$ is the ambiguity offset for the all-in-view solution, and the second term of $\zeta_i$ is the effect of the fault $\boldsymbol{\delta}_i$, as shown in  \eqref{eq-II-B-14}. Because the fault biases the all-in-view float ambiguities by an unknown amount, the probability mass of $\boldsymbol\Delta_0$ under $\mathcal{H}_i$ cannot be evaluated, and $\zeta_i$ is treated as a random variable with an \emph{arbitrary, unknown} distribution. By Lemma 1, $\breve{\epsilon}_0$ is independent of $\boldsymbol\Delta_0$; since $\boldsymbol{\delta}_i$ is independent of the noise, $\breve{\epsilon}_0$ is \emph{independent} of $\zeta_i$. For the fault-tolerant solution $\breve{x}_i$, which is unbiased under $\mathcal{H}_i$,
\begin{equation}
\label{eq-A-2}
\breve{x}_i - x = \breve{\epsilon}_i + \boldsymbol{\lambda}_i^{\top} \boldsymbol\Delta_i.
\end{equation}
Here, $\boldsymbol\Delta_i=\breve{\boldsymbol{a}}_i-\boldsymbol{a}_i$ is the ambiguity offset for the fault-tolerant solution. Since $\hat{\boldsymbol{a}}_i$ is not affected by the fault, a closed-form expression for the probability mass function of $\boldsymbol\Delta_i$ is available in \eqref{eq: prob_A_i_j}, and $\breve{\epsilon}_i$ is independent of $\boldsymbol\Delta_i$ by Lemma 1.
 
By contrast, $\zeta_i$ and $\breve{x}_i - x$ are \textit{statistically dependent} in general. Indeed, $\boldsymbol\Delta_0$ is a function of the noise of the all-in-view float ambiguities $\hat{\boldsymbol{a}}_0$, which is correlated with both $\breve{\epsilon}_i$ and the noise of the fault-tolerant float ambiguities $\hat{\boldsymbol{a}}_i$ (which determines $\boldsymbol\Delta_i$), because the two estimators share measurements. The proofs below therefore never assume this independence.
 
\subsection{Integrity Risk in an All-Float Case: Proof of \eqref{eq-III-E-2a} and \eqref{eq-III-E-2b}}
\label{appendix-B}

When all the solutions are float, there is no ambiguity-fixing event. Under $\mathcal{H}_0$, $\hat{x}_0 - x \sim \mathcal{N}(0, \hat{\sigma}_0^2)$, and dropping the event $\boldsymbol{y}\in\mathbb{C}$ from \eqref{eq: ir_q_i_def} and \eqref{eq: HMI_q_def} gives \eqref{eq-III-E-2a}. Under $\mathcal{H}_i$,
\begin{align}
&\mathrm{P}\left( \lvert \hat{x}_{0} - x \rvert > \ell \cap \boldsymbol{y} \in \mathbb{C} \,\middle|\, \mathcal{H}_i \right) \nonumber\\
&\qquad \leq \mathrm{P}\left( \lvert \hat{x}_0 - x\rvert > \ell \cap \lvert d_i \rvert \leq T_i \,\middle|\, \mathcal{H}_i \right)
\end{align}
and we also have
\begin{equation}
    \hat{x}_0 - x = \hat{\epsilon}_0 + \zeta_i, \quad \zeta_i = \boldsymbol{s}_{0}^{\top}\mathbf{F}_i\boldsymbol{\delta}_i,
\end{equation}
where $\zeta_i$ depends on the fault vector only and is therefore independent of the noise of both $\hat{x}_0$ and $\hat{x}_i$. On $\{\zeta_i \geq 0\}$, the upper tail satisfies, 
\begin{align}
\label{eq-A-B1}
&\left\{ \hat{x}_0 - x > \ell \right\} \cap \left\{ \lvert \hat{x}_0 - \hat{x}_i \rvert \leq T_i \right\} \nonumber \\
&\qquad \subseteq \left\{ \hat{x}_0 - x > \ell \right\} \cap \left\{ \hat{x}_i - \hat{x}_0 \geq -T_i \right\} \nonumber \\
&\qquad \subseteq \left\{ \hat{x}_i - x > \ell - T_i \right\}
\end{align}
and the lower tail satisfies
\begin{align}
\label{eq-A-B1-1}
&\left\{ \hat{x}_0 - x < -\ell \right\} \cap \left\{ \lvert \hat{x}_0 - \hat{x}_i \rvert \leq T_i \right\} \nonumber \\
&\qquad \subseteq \left\{ \hat{x}_0 - x < -\ell \right\} \nonumber \\
&\qquad \subseteq \left\{ \hat{\epsilon}_0 < -\ell \right\}.
\end{align}
The branch $\zeta_i<0$ is symmetric. Since $\zeta_i$ is independent of the noise of both $\hat{x}_0$ and $\hat{x}_i$,
\begin{align}
\label{eq-A-B2}
&\mathrm{P}\left( \lvert \hat{x}_0 - x\rvert > \ell \cap \lvert d_i \rvert \leq T_i \,\middle|\, \mathcal{H}_i \right) \nonumber \\
&\leq \left[ Q\!\left(\frac{\ell - T_i}{\hat{\sigma}_i}\right) + Q\!\left(\frac{\ell}{\hat{\sigma}_0}\right) \right] \left[\mathrm{P}(\zeta_i \geq 0) + \mathrm{P}(\zeta_i < 0)\right]
\end{align}
which gives \eqref{eq-III-E-2b}.
 
\subsection{Fault-Free Hypothesis: Proof of \eqref{eq-III-E-3}}
\label{appendix-C}

Under $\mathcal{H}_0$, we have $\breve{x}_0 - x = \breve{\epsilon}_0 + \boldsymbol{\lambda}_0^{\top} \boldsymbol\Delta_0$. Then, each monitored event $\mathcal{A}_{0,j}$ (i.e., $\boldsymbol\Delta_0=\boldsymbol\Delta_{0,j}$) in the definition of $\mathrm{IR}_0(\ell)$ contributes
\begin{align}
\label{eq-A-3}
&\mathrm{P}\left( \lvert \breve{x}_0 - {x}\rvert > \ell \cap \boldsymbol{y} \in \mathbb{C} \,\middle|\, \mathcal{H}_{0} \cap \mathcal{A}_{0,j} \right) \nonumber \\
& \quad \leq \mathrm{P}\left( \lvert \breve{\epsilon}_0 + \boldsymbol{\lambda}_0^{\top} \boldsymbol\Delta_0\rvert > \ell \,\middle|\, \mathcal{H}_{0} \cap \mathcal{A}_{0,j} \right) \nonumber \\
&\quad \leq Q\!\left( \frac{\ell - \boldsymbol{\lambda}_0^{\top} \boldsymbol\Delta_{0,j}}{\breve{\sigma}_{0}} \right) + Q\!\left( \frac{\ell + \boldsymbol{\lambda}_0^{\top} \boldsymbol\Delta_{0,j}}{\breve{\sigma}_{0}} \right)
\end{align}
because, by Lemma 1, the conditional distribution of $\breve{\epsilon}_0$ given $\mathcal{A}_{0,j}$ is $\mathcal{N}(0,\breve{\sigma}_0^2)$. Considering all of the monitored events gives \eqref{eq-III-E-3}.
 
\subsection{Faulty Hypotheses: Proof of \eqref{eq-III-E-4}}
\label{appendix-D}

For every $1 \leq i \leq N_{\mathrm{H}}$, let us define
\begin{equation}
    \mathcal{A}_i^{\mathrm{M}} = \bigcup_{j=0}^{N_{\mathrm{A},i}} \mathcal{A}_{i,j}
\end{equation}
as the union of the monitored events of the fault-tolerant solution. By the definition of $\mathrm{IR}_i(\ell)$ in \eqref{eq: ir_q_i_def}, 
\begin{equation}
    \mathrm{IR}_i(\ell) = \PH{i}\,\mathrm{P}(\mathrm{HMI}_q \cap \mathcal{A}_i^{\mathrm{M}} \mid \mathcal{H}_i).
\end{equation}
We denote the second term in the right-hand side as $P_i$, and an upper bound on it is given as
\begin{align}
\label{eq-A-5}
&P_i \triangleq \mathrm{P}(\mathrm{HMI}_q \cap \mathcal{A}_i^{\mathrm{M}} \mid \mathcal{H}_i) \leq \nonumber \\
& \quad ~~ \mathrm{P}\left( \lvert \breve{x}_0 - {x}\rvert > \ell \cap \lvert \breve{x}_0 - \breve{x}_i \rvert \leq T_i \cap \mathcal{A}_i^{\mathrm{M}} \,\middle|\, \mathcal{H}_{i} \right) .
\end{align}
Recall that, under $\mathcal{H}_i$, the error of the all-in-view fixed solution is given as
\begin{equation}
\breve{x}_0 - x = \breve{\epsilon}_0 + \zeta_i, \quad
\zeta_i \triangleq \boldsymbol{\lambda}_0^{\top} \boldsymbol\Delta_0 + \breve{\boldsymbol{s}}_{0}^{\top} \mathbf{F}_i \boldsymbol{\delta}_i.
\end{equation}
Splitting on the sign of $\zeta_i$ and on the two tails of $\breve{x}_0 - x$ yields four joint events. Let us consider $\zeta_i \geq 0$ first. For the upper tail, using the same proof as \eqref{eq-A-B1},
\begin{align}
\label{eq-A-6}
\left\{ \breve{x}_0 - x > \ell \right\} & \cap \left\{ \lvert \breve{x}_0 - \breve{x}_i \rvert \leq T_i \right\} \nonumber \\ & \qquad \subseteq \left\{ \breve{x}_i - x > \ell - T_i \right\},
\end{align}
and, for the lower tail, similar to \eqref{eq-A-B1-1},
\begin{align}
\label{eq-A-6-1}
\left\{ \breve{x}_0 - x < -\ell \right\} \cap \left\{ \lvert \breve{x}_0 - \breve{x}_i \rvert \leq T_i \right\} \subseteq \left\{ \breve{\epsilon}_0 < -\ell \right\}.
\end{align}
The branch $\zeta_i < 0$ is symmetric, with the roles of the tails interchanged. Hence, with all probabilities conditioned on $\mathcal{H}_i$, we get an upper bound for \eqref{eq-A-5} as
\begin{align}
\label{eq-A-8}
P_i \leq {} & \mathrm{P}\left( \breve{\epsilon}_0 < -\ell \cap \zeta_i \geq 0 \right) + \mathrm{P}\left( \breve{\epsilon}_0 > \ell \cap \zeta_i < 0 \right) \nonumber \\
& + \mathrm{P}\left( \breve{x}_i - x > \ell - T_i \cap \zeta_i \geq 0 \cap \mathcal{A}_i^{\mathrm{M}} \right) \nonumber \\
& + \mathrm{P}\left( \breve{x}_i - x < -(\ell - T_i) \cap \zeta_i < 0 \cap \mathcal{A}_i^{\mathrm{M}} \right)
\end{align}
where the intersection with $\mathcal{A}_i^{\mathrm{M}}$ has been dropped in the first two terms. Since $\breve{\epsilon}_0$ is symmetric and independent of $\zeta_i$, the first two terms sum to $Q(\ell/\breve{\sigma}_0)$. The last two joint events, however, \textit{cannot} be handled in this way, because $\zeta_i$ and $\breve{x}_i - x$ are \emph{dependent} as shown in Appendix \ref{appendix-A}. So, they are bounded by dropping the conditions on $\zeta_i$:
\begin{align}
\label{eq-A-9}
P_i \leq {} & Q\!\left( \frac{\ell}{\breve{\sigma}_{0}} \right)
+ \mathrm{P}\left( \breve{x}_i - x > \ell - T_i \cap \mathcal{A}_i^{\mathrm{M}} \right) \nonumber \\
& + \mathrm{P}\left( \breve{x}_i - x < -(\ell - T_i) \cap \mathcal{A}_i^{\mathrm{M}} \right) .
\end{align}
Expanding the last two terms over the monitored events with \eqref{eq-A-2}, and using the independence of $\breve{\epsilon}_i$ and $\boldsymbol\Delta_i$, each event $\mathcal{A}_{i,j}$ contributes
\begin{align}
\label{eq-A-10}
\PA{i}{j} \Bigg[ & Q\!\left( \frac{\ell - T_i - \boldsymbol{\lambda}_i^{\top} \boldsymbol\Delta_{i,j}}{\breve{\sigma}_{i}} \right)
 + Q\!\left( \frac{\ell - T_i + \boldsymbol{\lambda}_i^{\top} \boldsymbol\Delta_{i,j}}{\breve{\sigma}_{i}} \right) \Bigg]
\end{align}
which gives \eqref{eq-III-E-4}. If the fault-tolerant solution is float, $\mathcal{A}_i^{\mathrm{M}}$ is the certain event, $\breve{x}_i = \hat{x}_i$, and
\begin{equation}
P_i \leq {}  Q\!\left( \frac{\ell}{\breve{\sigma}_{0}} \right)
+ 2Q\left(\frac{\ell - T_i}{\hat{\sigma}_i}\right).
\end{equation}

\subsection{Efficient Evaluation of the Solution Separation Variance in \eqref{eq-fd-4}}
\label{appendix-E}

Equation \eqref{eq-fd-4} gives a formula to compute the solution separation variance $\sigma^2_{ss,i}$ as
\begin{equation}
    \sigma_{ss,i}^{2} = \left( \breve{\boldsymbol{s}}_{i} - \breve{\boldsymbol{s}}_{0} \right)^{\top} \mathbf{Q}_{yy} \left( \breve{\boldsymbol{s}}_{i} - \breve{\boldsymbol{s}}_{0} \right).
\end{equation}
It involves $\mathbf{Q}_{yy}$ and the coefficient vectors $\breve{\boldsymbol{s}}_i$. While the coefficient vectors $\breve{\boldsymbol{s}}_i$ are available in (batch) least-squares estimators, they are rarely formed explicitly in recursive estimators such as Kalman filters. Constructing them from the equivalent least-squares form of a Kalman filter would be costly in both computation and memory. Therefore, we derive a method to evaluate $\sigma^2_{ss,i}$  using only the covariance matrices of the float solutions, i.e., $
\mathbf{Q}_{\hat{a}\hat{a},i}$, $ \mathbf{Q}_{\hat{a}\hat{b},i}$, and $\mathbf{Q}_{\hat{b}\hat{b},i}$,
which are available from the estimators.

Let $\boldsymbol{\theta}_i$ denote the observable parameters under $\mathcal{H}_i$,
\begin{equation}
\label{eq: define_theta}
    \boldsymbol{\theta}_i = [{\boldsymbol{a}}_i^{\top},{\boldsymbol{b}}_i^{\top}]^{\top}.
\end{equation}
Let $\hat{\boldsymbol{\theta}}_i$ be the float solution, $\tilde{\boldsymbol{\theta}}_i=\hat{\boldsymbol{\theta}}_i-{\boldsymbol{\theta}}_i$ its error, and $\mathbf{P}_i = \mathrm{cov}(\tilde{\boldsymbol{\theta}}_i)$ its covariance matrix. The partition in \eqref{eq: define_theta} follows Section~\ref{sec3-fix}.  Let $\boldsymbol{\Pi}_i$ denote the matrix that maps the all-in-view parameter vector to ${\boldsymbol{\theta}}_i$, i.e., ${\boldsymbol{\theta}}_i=\boldsymbol{\Pi}_i{\boldsymbol{\theta}}_0$. It is a selection matrix if the parameters in $\boldsymbol{\theta}_i$ are a subset of those in $\boldsymbol{\theta}_0$; with the PAR in Section~\ref{sec3-par}, it also includes the transformations of the ambiguities (Remark~1). From  \eqref{eq: fixed_b}, write the fixed solution as
\begin{equation}
    \breve{x}_i = \boldsymbol{e}_q^{\top} \hat{\boldsymbol{b}}_i - \boldsymbol{\lambda}_i^{\top}(\hat{\boldsymbol{a}}_i-\breve{\boldsymbol{a}}_i) \triangleq\boldsymbol{g}_i^{\top}\hat{\boldsymbol{\theta}}_i + \boldsymbol{\lambda}_i^{\top}\breve{\boldsymbol{a}}_i
\end{equation}
where we define
\begin{equation}
\label{eq-E-2}
\boldsymbol{g}_i^{\top} = \begin{bmatrix} -\boldsymbol{\lambda}_i^{\top},~ \boldsymbol{e}_q^{\top} \end{bmatrix}, \qquad \boldsymbol{\lambda}_i^{\top} =\boldsymbol{e}_{q}^{\top} \mathbf{Q}_{\hat{b}\hat{a},i} \mathbf{Q}_{\hat{a}\hat{a},i}^{-1},
\end{equation}
where $\boldsymbol{e}_q$ selects the $q$-th position coordinate from $\boldsymbol{b}_i$.
For a float solution, $\boldsymbol{a}_i$ is empty (because it only includes the ambiguities to be fixed) and $\boldsymbol{g}_i = \boldsymbol{e}_q$. 

The test statistic is then written as
\begin{equation}
    \breve{x}_i - \breve{x}_0 = \boldsymbol{g}_i^{\top}\hat{\boldsymbol{\theta}}_i -  \boldsymbol{g}_0^{\top}\hat{\boldsymbol{\theta}}_0 + \boldsymbol{\lambda}_i^{\top}\breve{\boldsymbol{a}}_i - \boldsymbol{\lambda}_0^{\top}\breve{\boldsymbol{a}}_0.
\end{equation}
Under the fault-free hypothesis $\mathcal{H}_0$ and under the correct-fix events ($\breve{\boldsymbol{a}}_i = \boldsymbol{a}_i$ and $\breve{\boldsymbol{a}}_0 = \boldsymbol{a}_0$), 
\begin{equation}
    \breve{x}_i - \breve{x}_0 = \boldsymbol{g}_i^{\top}\tilde{\boldsymbol{\theta}}_i -  \boldsymbol{g}_0^{\top}\tilde{\boldsymbol{\theta}}_0,
\end{equation}
and thus the covariance is given as
\begin{equation}
\label{eq-E-4}
\sigma_{ss,i}^2 = \boldsymbol{g}_i^{\top}\mathbf{P}_i\boldsymbol{g}_i + \boldsymbol{g}_0^{\top}\mathbf{P}_0\boldsymbol{g}_0 - 2\,\boldsymbol{g}_i^{\top}\mathrm{cov}\left(\tilde{\boldsymbol{\theta}}_i, \tilde{\boldsymbol{\theta}}_0\right)\boldsymbol{g}_0 .
\end{equation}
Here, expanding the quadratic form and substituting $\boldsymbol{\lambda}_i$ from  \eqref{eq-E-2} yields,
\begin{align}
\label{eq-E-5}
\boldsymbol{g}_i^{\top}\mathbf{P}_i\boldsymbol{g}_i
&= \boldsymbol{\lambda}_i^{\top}\mathbf{Q}_{\hat{a}\hat{a},i}\boldsymbol{\lambda}_i - 2\,\boldsymbol{e}_q^{\top}\mathbf{Q}_{\hat{b}\hat{a},i}\boldsymbol{\lambda}_i + \boldsymbol{e}_q^{\top}\mathbf{Q}_{\hat{b}\hat{b},i}\boldsymbol{e}_q \nonumber \\
&= \boldsymbol{e}_q^{\top}\left(\mathbf{Q}_{\hat{b}\hat{b},i} - \mathbf{Q}_{\hat{b}\hat{a},i}\mathbf{Q}_{\hat{a}\hat{a},i}^{-1}\mathbf{Q}_{\hat{a}\hat{b},i}\right)\boldsymbol{e}_q \nonumber \\ & = \breve{\sigma}_i^2
\end{align}
and likewise $\boldsymbol{g}_0^{\top}\mathbf{P}_0\boldsymbol{g}_0 = \breve{\sigma}_0^2$. For the cross covariance, we first give the result
\begin{equation}
\label{eq: cov_thetas_result}
\mathrm{cov}\left(\tilde{\boldsymbol{\theta}}_i, \tilde{\boldsymbol{\theta}}_0\right) = \boldsymbol{\Pi}_i\mathbf{P}_0,
\end{equation}
and provide a proof as follows.

Following the measurement model in \eqref{eq-II-A-1} and the float solutions in Section~\ref{sec3-float}, we write  
\begin{equation}
    \hat{\boldsymbol{\theta}}_0 = \mathbf{N}_0^{-1}\mathbf{M}_0^{\top}\mathbf{W}_0\boldsymbol{y}, \quad \hat{\boldsymbol{\theta}}_i = \mathbf{L}_i\boldsymbol{y},
\end{equation}
where we define
\begin{equation}
\begin{gathered}
\mathbf{M}_0 = [\mathbf{A}_0, \mathbf{B}_0], \quad \mathbf{W}_0 = \mathbf{Q}_{yy}^{-1}, \\
\mathbf{N}_0 = \mathbf{M}_0^{\top}\mathbf{W}_0\mathbf{M}_0 = \mathbf{P}_0^{-1}, \quad \mathbf{L}_i = \mathbf{N}_i^{-1}\mathbf{M}_i^{\top}\mathbf{W}_i
\end{gathered}
\end{equation}
for the estimator \eqref{eq-III-C-1}. Then, 
\begin{equation}
\label{eq: cov_thetai_theta0}
\mathrm{cov}\left(\tilde{\boldsymbol{\theta}}_i, \tilde{\boldsymbol{\theta}}_0\right) = \mathbf{L}_i\mathbf{Q}_{yy}\mathbf{W}_0\mathbf{M}_0\mathbf{N}_0^{-1} = \mathbf{L}_i\mathbf{M}_0\,\mathbf{P}_0 .
\end{equation}
Under $\mathcal{H}_0$, as shown in \eqref{eq-II-A-1}, 
\begin{equation}
    \mathrm{E}[\boldsymbol{y}] = \mathbf{M}_0\boldsymbol{\theta}_0, \quad \mathrm{E}[\hat{\boldsymbol{\theta}}_i] = \mathbf{L}_i\mathbf{M}_0\boldsymbol{\theta}_0.
\end{equation}
Because the fault-tolerant float solution $\hat{\boldsymbol{\theta}}_i$ is an unbiased estimate of $\boldsymbol{\theta}_i = \boldsymbol{\Pi}_i\boldsymbol{\theta}_0$ for any $\boldsymbol{\theta}_0$, we have $\mathbf{L}_i\mathbf{M}_0=\boldsymbol{\Pi}_i$, and then \eqref{eq: cov_thetai_theta0} becomes \eqref{eq: cov_thetas_result}.

Substituting \eqref{eq-E-5} and \eqref{eq: cov_thetas_result} into \eqref{eq-E-4} gives,
\begin{equation}
\label{eq-E-8}
\sigma_{ss,i}^2 = \breve{\sigma}_i^2 + \breve{\sigma}_0^2 - 2\,\boldsymbol{g}_i^{\top}\boldsymbol{\Pi}_i\mathbf{P}_0\boldsymbol{g}_0
\end{equation}
which requires only the float covariance matrices $\mathbf{P}_i$ and $\mathbf{P}_0$ that are already available from the estimators. Based on the proof above, this formula holds whenever (a) the all-in-view float solution is given by the weighted least-squares estimator in \eqref{eq-II-B-1}, or an equivalent form such as a Kalman filter, and (b) the fault-tolerant float solution is an unbiased estimate under $\mathcal{H}_0$.

\subsection{Bounding the False Alert Probability}
\label{appendix-F}

This appendix proves that the thresholds in \eqref{eq-fd-3} bound the false alert probability by the total budget $\mathrm{P}_{\mathrm{FA}}$. Since the three coordinates are considered jointly, the subscript $q$ is kept where needed. As given in \eqref{eq: def_of_test_statistic}, the solution separation test statistic of the $q$-th coordinate is
\begin{equation}
    d_{i,q} =\left(\breve{\boldsymbol{s}}_{i}^{\top}-\breve{\boldsymbol{s}}_{0}^{\top}\right)\boldsymbol{y}+\boldsymbol{\lambda}_{i}^{\top}\breve{\boldsymbol{a}}_i-\boldsymbol{\lambda}_{0}^{\top}\breve{\boldsymbol{a}}_0,
\end{equation}
where the subscript $q$ is omitted on the right-hand side, and the false alert probability is
\begin{equation}
\label{eq: P_FA_true}
\mathrm{P}_{\mathrm{FA}}^{\mathrm{true}} = \mathrm{P}\left( \bigcup\nolimits_{q=1}^{3}\bigcup\nolimits_{i=1}^{N_{\mathrm{H}}} \left\{ \lvert d_{i,q} \rvert > T_{i,q} \right\} \,\middle|\, \mathcal{H}_0 \right) .
\end{equation}

In \eqref{eq-F-00}--\eqref{eq-F-3}, the subscript $q$ is omitted. Under $\mathcal{H}_0$, all float solutions are unbiased, and from Appendix \ref{appendix-A},
\begin{equation}
\label{eq-F-00}
    \breve{x}_i - x = \breve{\epsilon}_i + \boldsymbol{\lambda}_i^{\top}\boldsymbol{\Delta}_i
\end{equation}
for every $0 \leq i \leq N_{\mathrm{H}}$.
Hence, for $1 \leq i \leq N_{\mathrm{H}}$,
\begin{equation}
\label{eq-F-1}
\mathcal{H}_0: \ d_i = n_i + \boldsymbol{\lambda}_i^{\top}\boldsymbol{\Delta}_i - \boldsymbol{\lambda}_0^{\top}\boldsymbol{\Delta}_0,
\end{equation}
with the noise term $n_i$ given as
\begin{equation}
    \quad n_i = \left(\breve{\boldsymbol{s}}_i^{\top} - \breve{\boldsymbol{s}}_0^{\top}\right)\boldsymbol{\varepsilon}, \quad  n_i \sim \mathcal{N}(0, ~ \sigma_{ss,i}^2).
\end{equation}
The probability of the event $\lvert d_i\rvert>T_i$ under $\mathcal{H}_0$ is
\begin{equation}
\label{eq-F-2}
\mathrm{P}\left(\lvert n_i+\boldsymbol{\lambda}_i^{\top}\boldsymbol{\Delta}_i - \boldsymbol{\lambda}_0^{\top}\boldsymbol{\Delta}_0 \rvert > T_i \middle| \mathcal{H}_0\right),
\end{equation}
which has no closed-form expression. This is because, $\boldsymbol{\Delta}_0$ and $\boldsymbol{\Delta}_i$ are determined by the all-in-view and fault-tolerant float ambiguities, whose errors are correlated; their joint probability mass function cannot be evaluated analytically. In addition, by Lemma 1, $\breve{\epsilon}_i$ is independent of $\boldsymbol{\Delta}_i$ but not of $\boldsymbol{\Delta}_0$, and vice versa, so $n_i$ is not independent of the ambiguity offsets.

To address this, we derive a closed-form upper bound on the false alert probability as follows. For the variables $\alpha_i \geq 0$ and $\alpha_0 \geq 0$ in \eqref{eq-fd-3}, the triangle inequality applied to \eqref{eq-F-1} gives
\begin{align}
\label{eq-F-3}
\left\{ \lvert d_i \rvert > T_i \right\} \subseteq {} & \left\{ \lvert n_i \rvert > T_i - \alpha_i - \alpha_0 \right\} \cup \left\{ \lvert \boldsymbol{\lambda}_i^{\top}\boldsymbol{\Delta}_i \rvert > \alpha_i \right\} \nonumber \\
& \cup \left\{ \lvert \boldsymbol{\lambda}_0^{\top}\boldsymbol{\Delta}_0 \rvert > \alpha_0 \right\} .
\end{align}
Taking the union over $i$ and $q$ and applying the union bound to the noise terms yields
\begin{align}
\label{eq-F-4}
\mathrm{P}_{\mathrm{FA}}^{\mathrm{true}} \leq {} & \sum_{q=1}^{3}\sum_{i=1}^{N_{\mathrm{H}}} 2Q\left( \frac{T_{i,q} - \alpha_{i,q} - \alpha_{0,q}}{\sigma_{ss,i,q}} \right) \nonumber \\
& + \sum_{i=0}^{N_{\mathrm{H}}} \mathrm{P}\left( \bigcup\nolimits_{q=1}^{3}\left\{\lvert \boldsymbol{\lambda}_{i,q}^{\top}\boldsymbol{\Delta}_i \rvert > \alpha_{i,q}\right\} \,\middle|\, \mathcal{H}_0 \right),
\end{align}
where the events of the ambiguity offset $\boldsymbol{\Delta}_i$ are kept as a union over the coordinates.
This upper bound requires no independence assumption, and each term can be evaluated in closed form. Since $\boldsymbol{\Delta}_i$ either takes a monitored value $\boldsymbol{\Delta}_{i,j}$ determined in Section~\ref{sec3-cand} or is unmonitored,
\begin{align}
\label{eq-F-5}
& \mathrm{P}\left( \bigcup\nolimits_{q=1}^{3}\left\{\lvert \boldsymbol{\lambda}_{i,q}^{\top}\boldsymbol{\Delta}_i \rvert > \alpha_{i,q}\right\} \,\middle|\, \mathcal{H}_0 \right) \nonumber \\
& \leq \sum_{q=1}^{3}\sum_{j=1}^{N_{\mathrm{A},i}} \mathbbm{1}\left(\lvert \boldsymbol{\lambda}_{i,q}^{\top}\boldsymbol{\Delta}_{i,j} \rvert > \alpha_{i,q}\right) \PA{i}{j} + \mathrm{P}_{\mathrm{A},\NM,i} \nonumber \\
& = \sum_{q=1}^{3}\left[\sum_{j=1}^{N_{\mathrm{A},i}} \mathbbm{1}\left(\lvert \boldsymbol{\lambda}_{i,q}^{\top}\boldsymbol{\Delta}_{i,j} \rvert > \alpha_{i,q}\right) \PA{i}{j} + \omega_q\mathrm{P}_{\mathrm{A},\NM,i}\right]
\end{align}
for $0\leq i\leq N_{\mathrm{H}}$, where the weight $\omega_q$ is given by
\begin{equation}
    \omega_q = \mathrm{P}_{\mathrm{FA},q} / \mathrm{P}_{\mathrm{FA}}.
\end{equation}
It follows from \eqref{eq-fd-alpha} that each bracket in \eqref{eq-F-5} does not exceed $\mathrm{P}_{\mathrm{FA},q}^{\mathrm{a}}/(N_{\mathrm{H}}+1)$, and thus the second term in \eqref{eq-F-4} does not exceed $\sum_q\mathrm{P}_{\mathrm{FA},q}^{\mathrm{a}}$. Also, it follows from \eqref{eq-fd-3} that the first term in \eqref{eq-F-4} equals $\sum_q\mathrm{P}_{\mathrm{FA},q}^{\mathrm{n}}$. Therefore,
\begin{equation}
    \mathrm{P}_{\mathrm{FA}}^{\mathrm{true}} \leq \sum_{q=1}^{3}\left(\mathrm{P}_{\mathrm{FA},q}^{\mathrm{n}}+\mathrm{P}_{\mathrm{FA},q}^{\mathrm{a}}\right) = \mathrm{P}_{\mathrm{FA}},
\end{equation}
i.e., the false alert probability is bounded by the total false alert budget. Similar to the integrity risk in \eqref{eq-III-E-7}, the bound holds for the sum over the coordinates rather than for each coordinate individually. If the all-in-view or a fault-tolerant solution is replaced by the float solution as described in Section~\ref{sec3-cand}, the bound still holds.



\end{document}